\pdfoutput=1
\documentclass[letterpaper]{article}
\usepackage{aaai2027}
\nocopyright
\usepackage[hyphens]{url}
\usepackage{graphicx}
\usepackage{natbib}
\usepackage{caption}
\usepackage{amsmath}
\usepackage{amssymb}
\usepackage{mathtools}
\usepackage{amsthm}
\usepackage{bm}
\usepackage{booktabs}
\usepackage{multirow}
\usepackage{xcolor}
\usepackage{soul}
\usepackage{pifont}
\usepackage{algorithm}
\usepackage{algpseudocode}

\definecolor{second}{HTML}{DAE8FC}
\definecolor{best}{HTML}{FFCCC9}
\newcommand{\secondhl}{\sethlcolor{second}\hl}
\newcommand{\besthl}{\sethlcolor{best}\hl}

\theoremstyle{plain}

\theoremstyle{definition}

\theoremstyle{remark}

\title{Recovering Degradations with Generative Models:\\
    A Consistency-Aware Distillation Network for Infrared and Visible Image Fusion}
\author{
    Hongwei Yu\textsuperscript{\rm 1,\rm 2}\equalcontrib,
    Daoqing Zha\textsuperscript{\rm 2}\equalcontrib,
    Jiawei Li\textsuperscript{\rm 2}\corresponding,
    Yudong Zhang\textsuperscript{\rm 3},
    Xiaowen Zhang\textsuperscript{\rm 2},\\
    Yancheng Bai\textsuperscript{\rm 1}\corresponding\thanks{Project lead.},
    Lei Sun\textsuperscript{\rm 1}
}
\affiliations{
    \textsuperscript{\rm 1}Amap, Alibaba Group\\
    \textsuperscript{\rm 2}University of Science and Technology Beijing\\
    \textsuperscript{\rm 3}Ling Team, Ant Group\\
    ljw19970218@163.com, yancheng.byc@alibaba-inc.com
}

\begin{document}

\maketitle

\begin{abstract}
	Infrared and visible image fusion (IVIF) is capable of providing high-quality fusion results for real-world complex environments. Current approaches further develop dedicated strategies for more challenging degradation scenarios. However, they typically introduce priors of particular degradation to guide restoration, thereby limiting the ability to produce robust fusion results under different degradations.
    Generative models can alleviate this dependence by learning scene distributions, but unconstrained generation may introduce content inconsistent with source images.
    To handle these issues, we propose a consistency-aware distillation network with generative models for the degraded IVIF task, termed CADFusion. 
    The central insight of our approach lies in exploiting generative capabilities to learn latent distributions for achieving fusion images. We establish this generation-fusion paradigm by formulating a distillation pipeline. Multimodal generative models provide image-conditioned guidance during distillation, which helps reduce content drift while enriching the details of fused images.
    Furthermore, the efficient-aggregation block (EAB) can capture salient fusion tokens with low cost. Extensive experiments under various degradations on two datasets demonstrate that our method produces visually appealing fused images and exhibits favorable performance on down-stream tasks.

\end{abstract}

\section{Introduction}

In some complex environments, infrared and visible image fusion (IVIF) is introduced to obtain visually appealing fusion results \cite{liu2024coconet, liu2024infrared}. Infrared imaging captures thermal radiation to highlight salient objects in a scene, $e.g.$, humans. Visible images rely on natural illumination to offer rich texture details that are consistent with the human visual system. Integrating complementary information from both modalities into one fused image facilitates more desirable contents for researchers \cite{li2023learning, li2026multi, liu2024promptfusion}. Furthermore, IVIF has been widely applied in critical applications, including autonomous driving \cite{li2023rgb}, nighttime surveillance \cite{ma2025bilevel, li2025difiisr} and multi-modality perception \cite{li2023gesenet, jiang2024multispectral, jiang2025harmonized}.

\begin{figure}[t]
	\centering
	\includegraphics[width=\columnwidth]{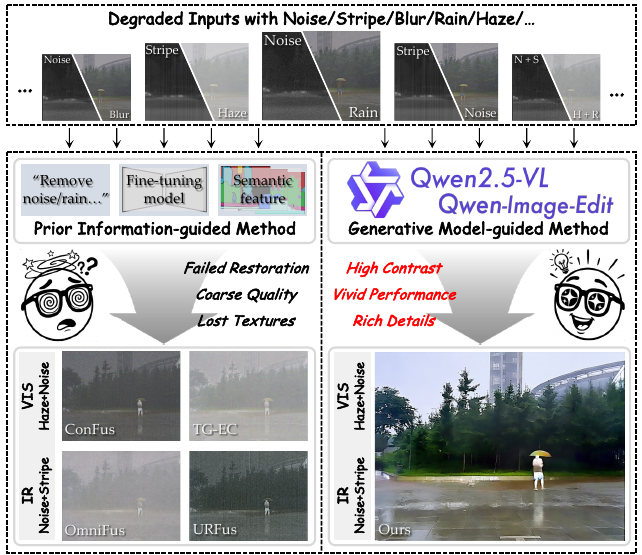}
	\caption{Schematic illustration of different degradation mitigation approaches. It is obvious that our proposed generative model-guided method can achieve better fusion results under degradation scenarios.}
	\label{first}	
\end{figure}

Current popular methods leverage deep learning technique to model IVIF in real-world datasets \cite{zhao2024image, bai2025task, bai2025refusion}. With technological advances, researchers have further challenged IVIF in more complicated degradation settings \cite{yi2024text}. By synthesizing degradations, such as rain, snow and blur, on the source images, they develop dedicated approaches to achieve robust reconstruction and fusion. 
\ding{182} As shown in Fig.~\ref{first}, these methods typically use fine-tuning, text prompts or semantic information to restore particular degradations before fusion. Such degradation-specific guidance may limit their generalization to diverse or compound degradation scenarios.

As a mainstream paradigm in modern generative modeling, latent diffusion models (LDMs) \cite{rombach2022high} exhibit powerful complex-distribution modeling ability to broaden the prospects for the IVIF task. They are capable of synthesizing ignored detailed textures that models autonomously identify, aiming at improving the performance of fused results \cite{liang2025fusioninv, hua2026decoupling}. LD-RPS~\cite{li2025ldrps} guides latent diffusion with degraded observations via recurrent posterior sampling.
\ding{183} However, textures generated from learned priors may not be consistent with the original content of source images. Such generation-induced content drift can reduce scene consistency and introduce errors in down-stream tasks.

In degraded scenarios, generative model-based IVIF methods can utilize strong priors and reconstruction abilities to counteract degradation effects, enabling fused images to better preserve perceptual quality and structural stability. \ding{184} Existing approaches, like \cite{Cao_2025_ICCV}, depend solely on text conditions to provide the requirements associated with different degraded scenarios. In cases of intricate degradations, text conditions are unable to supply sufficient information for generative models to recover missing details of results, thereby inducing a deterioration in fusion quality.

To obtain robust fusion results against various degradations, we propose a consistency-aware distillation network with generative models, called CADFusion, for realizing the IVIF task in degraded environments. Rather than designing a dedicated restoration process for each degradation, CADFusion formulates degraded IVIF as a conditional generation process. The overall network is constructed through a distillation pipeline. During training, a multimodal generative model produces an optimized reference target shared by the teacher and student networks, thereby constraining both networks toward consistent scene content. The student takes degraded infrared and visible images as conditional inputs and learns the generative capability of the teacher through prediction and intermediate attention losses. Moreover, we incorporate an efficient-aggregation block (EAB) to derive fusion tokens from different modalities. It accentuates salient features while lowering computational cost. As illustrated in Fig.~\ref{first}, our method differs from existing approaches by learning fusion through generative distillation instead of applying degradation-specific restoration before fusion. In summary, the core contributions of this work are as follows:
\begin{itemize}
	\item We propose CADFusion to ensure robust fused images under various degradation scenarios, which is built upon a generative model and resists degradation by learning the distributional representation of scenes.
	\item To reduce content drift between fusion results and source images, a distillation pipeline is developed, where student and teacher networks share the same optimized target as a common content constraint.
	\item Leveraging multimodal generative models for information completion provides richer details in fused images. In addition, efficient-aggregation block can further extract salient fusion tokens with a lower cost.
	\item Extensive experiments conducted across multiple datasets and degradation scenarios validate that our CADFusion can achieve robust fusion results and maintain high accuracy in down-stream tasks.
\end{itemize}

\section{Related Works}

\subsection{Infrared and Visible Image Fusion for Degradation}

For the IVIF task under degraded conditions, it is essential to not only effectively capture salient information from multiple modalities, but also to alleviate detrimental effects caused by degradation on fusion results \cite{xu2025dream, yu2026hybrid, li2026focusing}. There are two types of degradation: adversarial noise and environmental interference. When the fusion network is subjected to adversarial perturbations, fusion results tend to exhibit undesirable adversarial noise \cite{yu2026medusa, yu2024step}. 
\cite{li2025a2rnet} redesigned the adversarial attack and training paradigms specifically for the IVIF task. A U-Net-based backbone \cite{ronneberger2015u} was adopted to filter adversarial noise. Owing to the limitation of real-world degraded scenarios in existing public datasets \cite{jia2021llvip, tang2022image, liu2022target}, researchers typically rely on simulation techniques to model environmental conditions, $e.g.$, rain, snow, fog, and Gaussian noise. Compared with adversarial noise, environmental interference directly applies degradations to source images instead of adding perturbations during gradient back-propagation. \cite{sun2025task} employed a Mixture-of-Experts (MoE) framework to construct a task-aware gating network. \cite{Cao_2025_ICCV} proposed a language-guided fusion framework for handling multiple degradations, termed MMAIF. It can address diverse scenarios, even compound degradations.

\subsection{Image Generative Models}

Since the release of Stable Diffusion 3 \cite{esser2024scaling}, researchers have increasingly focused on multimodal ``Text+Image-to-Image'' generative models \cite{xu2025scalar, jin2025scar, yu2025dadet}. As a representation, the Qwen-Image series \cite{wu2025qwen} proposed by Alibaba employs multi-task and progressive training to support image generation, reconstruction, and editing tasks. GPT-4o Image Generation \cite{openai2025} adopts an autoregressive model embedded in the native GPT-4o framework, enabling the generation of high-quality outputs. Gemini 2.5 Flash Image, also known as Nano Banana \cite{gemini2025}, realizes efficient image generation and editing in user-oriented scenarios. Firefly Image Model 4 \cite{adobe2025} from Adobe improves prompt responsiveness and controllability in the image generation task. Beyond image editing, FE2E~\cite{wang2026fe2e} adapts a pretrained image editor for joint depth and surface normal estimation.

Under environmental interference degradation, source images may lose useful information. It prevents the generation of visually appealing fusion results. RAGSR~\cite{he2025ragsr} uses region-specific text guidance to recover fine details in diffusion-based image super-resolution. To this end, we attempt to introduce image generative models into the IVIF task, leveraging generative capabilities to restore missing textures in fused images. Note that our method does not merely reconstruct source images prior to fusion, but rather adopts a generative-capable architecture to solve degradation.

\section{Proposed Method}

\subsection{Motivation}

When scenes are subjected to degradation, details in source images inevitably suffer loss. Existing approaches \cite{yi2024text, tang2024drmf} attempt to address this issue by leveraging prior information. However, they lack generalization in diverse degradation scenarios and instead concentrate on specific cases. Researchers have explored the incorporation of generative models for scene restoration, yet their fused results may be inconsistent with the original scene \cite{liang2025fusioninv}. In addition, how to retain more effective features within generative models for enhancing fusion performance is still a challenge \cite{Cao_2025_ICCV}. In a word, our motivation is to utilize generative models for developing an IVIF framework that preserves scene consistency and delivers high-quality restoration under degradations.

\subsection{Overview}

\begin{figure*}[t]
	\centering
	\includegraphics[width=\textwidth]{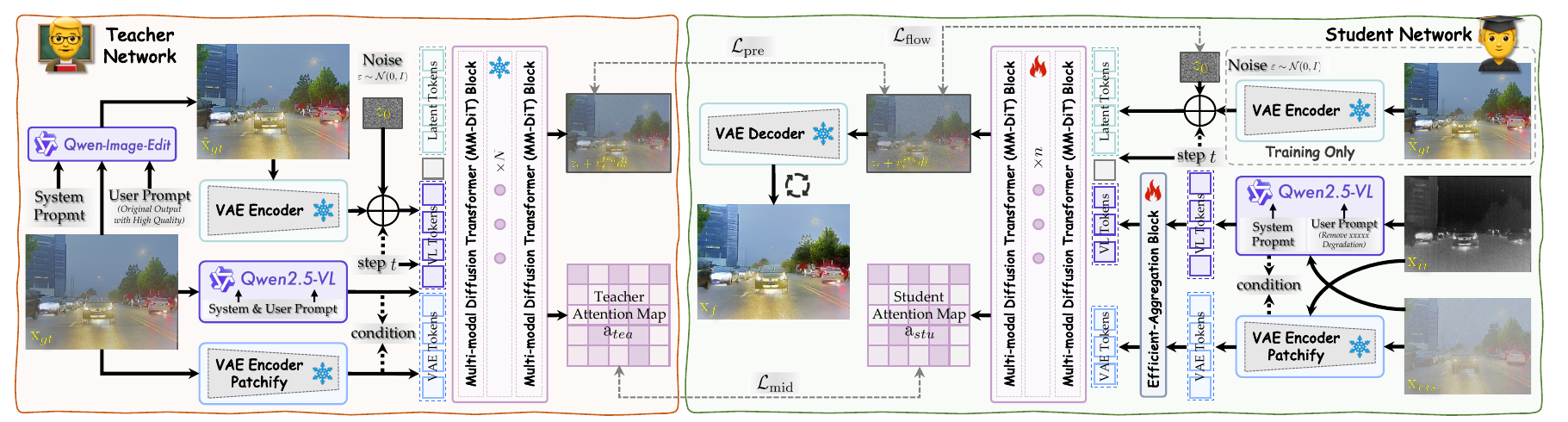}
	\caption{Framework of the proposed CADFusion. The teacher network provides generative targets, $i.e.$, the optimized reference target, for the student network, while transferring its generative capability through distillation. 
	}
	\label{network}	
\end{figure*}

Considering the parameter size in existing image generative models, we employ a distillation pipeline for transferring the generative capability of a large-scale model (teacher network $\mathcal{T}$) to a lightweight model (student network $\mathcal{S}$). In other words, the proposed CADFusion establishes high-quality reference images from $\mathcal{T}$ that provide superior learning targets for $\mathcal{S}$. As illustrated in Fig.~\ref{network}, we select LRRNet \cite{li2023lrrnet} as the initial fusion target $\mathrm{x}_{gt}$ and feed it into Qwen-Image-Edit \cite{wu2025qwen} to get an optimized reference target $\tilde{\mathrm{x}}_{gt}$. $\tilde{\mathrm{x}}_{gt}$ as target and $\mathrm{x}_{gt}$ as condition are injected into different encoders. At step $t$, the random Gaussian noise $z_0$ is processed to $z_t$ by multi-modal diffusion transformer (MM-DiT) blocks \cite{esser2024scaling} for estimating velocity field $v_{t}^{tea}$ and corresponding sample $z_{t} + v_{t}^{tea}dt$. Note that all token-level operations are performed in the latent space.
During training, $\tilde{\mathrm{x}}_{gt}$ is used to construct $z_t$, while the degraded source images $\mathrm{x}_{ir}$ and $\mathrm{x}_{vis}$ provide the conditional inputs to $\mathcal{S}$.
Efficient-aggregation block (EAB) shortens and aligns tokens from different modalities, aiming to provide more accurate feature representations. After obtaining $v_{t}^{stu}$ and $z_{t} + v_{t}^{stu}dt$, VAE decoder is used to generate fused image $\mathrm{x}_{f}$.

In summary, 
the teacher network provides generative targets and distillation supervision for the student network,
while the student network leverages the acquired generative capability to accomplish the IVIF task under degraded scenarios. During the distillation stage, we compute generative prediction loss $\mathcal{L}_{\mathrm{pre}}$ and middle attention loss $\mathcal{L}_{\mathrm{mid}}$ with velocity fields and intermediate feature maps, respectively. Conditional flow matching loss $\mathcal{L}_{\mathrm{flow}}$ is conducted to supervise the velocity field estimation in training stage of the student network.

\subsection{Distillation Pipeline}

In the proposed distillation pipeline, the target of the teacher and student network is unified to generate an optimized reference target $\tilde{\mathrm{x}}_{gt}$. This process can be quantified as follows:
\begin{equation}
	\min_{\theta_{stu}}\ \mathbb{E}_{\mathrm{c}_{stu}}\Big[
	\mathcal{L}\big(\underbrace{\mathcal{T}(\mathrm{c}_{tea};\theta_{tea})}_{\mathrm{const w.r.t. }\theta_{stu}},\mathcal{S}(\mathrm{c}_{stu};\theta_{stu})\big)
	\Big],
\end{equation}
where $\mathrm{c}$ and $\theta$ represent condition and network parameters. Unlike the teacher network, the student network takes degraded source images as its conditional input.

\subsubsection{Teacher Network}

Specifically, we first apply an image generative model $\mathcal{G}$ in $\mathcal{T}$ to enhance $\mathrm{x}_{gt}$. Qwen-Image-Edit \cite{wu2025qwen} is used to generate an image-conditioned target, as it supports multi-modality inputs combining text with images at the user end. Therefore, we feed $\mathrm{x}_{gt}$, system prompt $\mathrm{p}_{s}$ and user prompt $\mathrm{p}_{u}$ into it for achieving $\tilde{\mathrm{x}}_{gt}$. It is defined as:
\begin{equation}
	\tilde{\mathrm{x}}_{gt} = \mathcal{G}\left(\mathrm{x}_{gt}, \mathrm{p}_{s}, \mathrm{p}_{u}\right),
\end{equation}
where $\mathrm{p}_{s}$ remains the default configuration and $\mathrm{p}_{u}$ is set to \texttt{<Original Output with High Quality>}. Conditioned on the original content, the model enhances $\mathrm{x}_{gt}$ to produce $\tilde{\mathrm{x}}_{gt}$ with improved contrast, color, illuminance and related visual attributes. $\tilde{\mathrm{x}}_{gt}$ and $\mathrm{x}_{gt}$ are respectively used as the target and condition in the generation process of $\mathcal{T}$. Within the latent space, $\tilde{\mathrm{x}}_{gt}$ is encoded into the representation $z_1$ by the VAE encoder:
\begin{equation}
	\label{z1}
	z_1 = \mathbf{VAE}(\tilde{\mathrm{x}}_{gt}),
\end{equation}
where $\mathbf{VAE}(\cdot)$ is derived from Qwen \cite{wu2025qwen}. At the $t$-th step, $z_1$ and random gaussian noise $z_0 \sim \mathcal{N}(0, I)$ are linearly interpolated according to a probabilistic path to get $z_t$, which can be formulated as:
\begin{equation}
	\label{zt}
	z_t = tz_1 + (1-t)z_0.
\end{equation}
Meanwhile, $\mathbf{x}_{gt}$ is fed into Qwen2.5-VL \cite{bai2025qwen2} and the VAE encoder with patchify to obtain corresponding conditional tokens:
\begin{equation}
	\mathrm{vl}_{tea} = \mathbf{VL}(\mathrm{x}_{gt}, \mathrm{p}_{s}, \mathrm{p}_{u}),
\end{equation}
\begin{equation}
	\mathrm{vae}_{tea} = \mathrm{Patchify}\big[\mathbf{VAE}(\mathrm{x}_{gt})\big].
\end{equation}
Qwen2.5-VL offers rich feature representations from its multimodal architecture, which keeps $\mathrm{p}_{s}$ and $\mathrm{p}_{u}$ the same as those of $\mathcal{G}$. We finally leverage $z_t$, $\mathrm{vl}_{tea}$ and $\mathrm{vae}_{tea}$ to estimate the velocity field $v_{t}^{tea}$ within an $N$-layer MM-DiT block. It is worth noting that $t$ is additionally encoded via time embedding. This procedure is expressed as:
\begin{equation}
	v_{t}^{tea} = \mathcal{M}_{tea}(z_t, t, \mathrm{vl}_{tea}, \mathrm{vae}_{tea}),
\end{equation}
where $\mathcal{M}_{tea}$ is the MM-DiT block of the teacher network. The estimated sample at step $t$ can be formulated as: $z_{t} + v_{t}^{tea}dt$. In addition, all modules of the teacher network are frozen and do not participate in gradient back-propagation.

\begin{figure}[t]
	\centering
	\includegraphics[width=\linewidth]{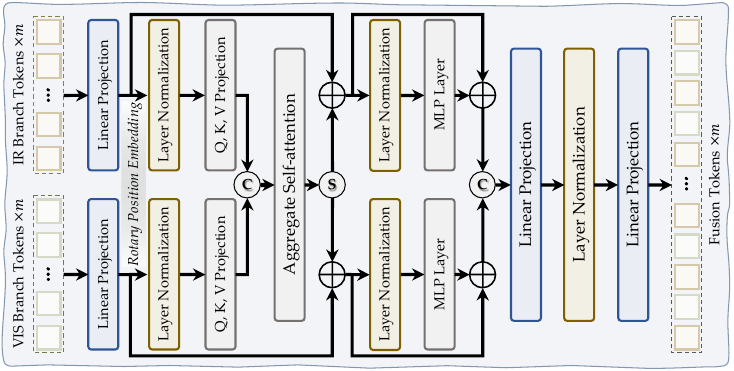}
	\caption{Specific details of EAB. The number of fusion tokens remains consistent with that of the IR or VIS inputs, while maintaining favorable visual quality.}
	\label{EAB}	
\end{figure}

\subsubsection{Student Network}

During training, the student network first needs Eqs.~\ref{z1} and \ref{zt} to obtain $z_t$ in the latent space. In contrast to $\mathcal{T}$, degraded source images $\mathrm{x}_{ir}$ and $\mathrm{x}_{vis}$ are treated as conditional inputs for $\mathcal{S}$, and are converted into tokens through Qwen2.5-VL and a patchified VAE encoder. Taking the infrared branch as an example:
\begin{equation}
	\mathrm{vl}_{ir} = \mathbf{VL}(\mathrm{x}_{ir}, \mathrm{p}_{s}, \hat{\mathrm{p}}_{u}),
\end{equation}
\begin{equation}
	\mathrm{vae}_{ir} = \mathrm{Patchify}\big[\mathbf{VAE}(\mathrm{x}_{ir})\big].
\end{equation}
The user prompt $\hat{\mathrm{p}}_{u}$ is set to \texttt{<Remove xxxxx Degradation>}. To improve the fidelity of representations across different modalities, EAB shown in Fig.~\ref{EAB} is incorporated to refine these tokens. Assuming that the infrared and visible branches each take $m$ tokens as input, we apply rotary position embedding (RoPE) \cite{su2024roformer} after linear projection to perform the embedding. This formulation is independent of absolute position indexing and remains robust to variations in resolution, cropping, and patch count. During the aggregate self-attention operation, RoPE-enhanced features enable more effective cross-modal representation learning compared to those with absolute positional embedding. Furthermore, fusion tokens retain only $m$ cores, which ensures that the module focuses on salient features and reduces computational overhead. We define the process of EAB as follows:
\begin{equation}
	\mathrm{vl}_{stu}=\mathbf{EAB}(\mathrm{vl}_{ir}, \mathrm{vl}_{vis}),
\end{equation}
\begin{equation}
	\mathrm{vae}_{stu}=\mathbf{EAB}(\mathrm{vae}_{ir}, \mathrm{vae}_{vis}).
\end{equation}
Subsequently, $n$ layers of MM-DiT block are conducted to estimate the velocity field $v_{stu}$ based on $z_t$, $t$, $\mathrm{vl}_{stu}$, and $\mathrm{vae}_{stu}$:
\begin{equation}
	v_{t}^{stu} = \mathcal{M}_{stu}(z_t, t, \mathrm{vl}_{stu}, \mathrm{vae}_{stu}).
\end{equation}
The predicted sample at step $t$ is $z_t + v_t^{stu}dt$. Note that only EAB and the MM-DiT blocks are learnable in the student network, while the other modules remain frozen. During inference, sampling starts from $z_0 \sim \mathcal{N}(0,I)$ and is iteratively guided by $v_t^{stu}$ conditioned on the degraded source images. The final latent representation is decoded by the VAE decoder to obtain $\mathrm{x}_f$.

\subsection{Loss Function}


\begin{algorithm}[t]
    \caption{Training process of CADFusion}
    \label{alg}
    \begin{algorithmic}[1]
        \Require Initial fusion target $\mathrm{x}_{gt}$, degraded images
        $(\mathrm{x}_{ir},\mathrm{x}_{vis})$, prompts
        $(\mathrm{p}_{tea},\mathrm{p}_{stu})$, training steps $T$,
        student parameters $\theta_{stu}$
        \Ensure Updated student parameters $\theta_{stu}$

        \For{$k=1$ to $T$}
            \State $\tilde{\mathrm{x}}_{gt}\gets
            \mathcal{G}(\mathrm{x}_{gt},\mathrm{p}_{tea})$,
            $z_1\gets\mathbf{VAE}(\tilde{\mathrm{x}}_{gt})$
            \State $z_0\sim\mathcal{N}(0,I)$,
            $t\sim\mathcal{U}(0,1)$,
            $z_t\gets tz_1+(1-t)z_0$

            \Statex \% \textit{Teacher network $\mathcal{T}$}
            \State $(v_{tea},a_{tea}) \gets \mathcal{T} (z_t,\mathrm{x}_{gt},\mathrm{p}_{tea},t)$

            \Statex \% \textit{Student network $\mathcal{S}$}
            \State $(v_{stu},a_{stu}) \gets \mathcal{S} (z_t,\mathrm{x}_{ir},\mathrm{x}_{vis}, \mathrm{p}_{stu},t)$

            \State $\mathcal{L}\gets
            \alpha\mathcal{L}_{\mathrm{flow}}
            +\beta\mathcal{L}_{\mathrm{pre}}
            +\gamma\mathcal{L}_{\mathrm{mid}}$
            
            \State $\theta_{stu} \gets \mathrm{Update}
            (\theta_{stu},\nabla_{\theta_{stu}}\mathcal{L})$
        \EndFor
    \end{algorithmic}
\end{algorithm}

To supervise the distillation pipeline, we design three loss functions, $i.e.$, conditional flow matching loss $\mathcal{L}_\mathrm{flow}$, generative prediction loss $\mathcal{L}_\mathrm{pre}$ and middle attention loss $\mathcal{L}_\mathrm{mid}$. Inspired by \cite{tong2023conditional}, conditional flow matching interprets the student network $\mathcal{S}$ as a time-evolving probabilistic path $\mathbb{P}_t$, which transforms a simple distribution $\mathbb{P}_0(z)$ into the data distribution $\mathbb{P}_1(z|\mathrm{c})$. This path is driven by a velocity field v, guiding the samples to evolve with ordinary differential equation (ODE):
\begin{equation}
	\frac{dz_t}{dt} = v(z_t, t, \mathrm{p} ,\mathrm{c}).
\end{equation}
Note that a multimodal generative model is used in $\mathcal{S}$, and the prompt $\mathrm{p}$ also affects the progression of the distribution. Thus, we define $\mathcal{L}_\mathrm{flow}$ in terms of:
\begin{equation}
	\begin{aligned}
		\mathcal{L}_{\mathrm{flow}}
		= \mathbb{E}_{z_t, \mathrm{c}_{stu}} \bigl[\omega(t)\cdot
		\lVert {} & v_{stu}(z_t, \mathrm{c}_{stu}, \mathrm{p}_{stu}, t) \\
		& - (z_1-z_0) \rVert^2_2\bigr],
	\end{aligned}
\end{equation}
where $z_0 \sim \mathcal{N}(0, I)$, $(\mathrm{c}_{stu}, z_1) \sim \mathcal{C}$ and $t \sim \mathcal{U}(0,1)$. $\omega(t)$ is a default weight. 

During distillation, we need to further optimize the consistency between intermediate features and final outputs of $\mathcal{T}$ and $\mathcal{S}$. The loss for predicted velocity field and middle-layer attention maps are calculated separately as follows:
\begin{equation}
	\begin{aligned}
		\mathcal{L}_{\mathrm{pre}}
		= \mathbb{E}_{z_t, \mathrm{c}_{stu}} \bigl[\lVert {}
		& v_{stu}(z_t, \mathrm{c}_{stu}, \mathrm{p}_{stu}, t) \\
		& - \mathrm{sg}\bigl(v_{tea}(z_t, \mathrm{c}_{tea}, \mathrm{p}_{tea}, t)\bigr)
		\rVert^2_2\bigr],
	\end{aligned}
\end{equation}
\begin{equation}
	\begin{aligned}
		\mathcal{L}_{\mathrm{mid}}
		= \mathbb{E}_{z_t, \mathrm{c}_{stu}} \bigl[\lVert {}
		& \mathrm{a}_{stu}(z_t, \mathrm{c}_{stu}, \mathrm{p}_{stu}, t) \\
		& - \mathrm{sg}\bigl(\mathrm{a}_{tea}(z_t, \mathrm{c}_{tea}, \mathrm{p}_{tea}, t)\bigr)
		\rVert^2_2\bigr],
	\end{aligned}
\end{equation}
where $\mathrm{sg}(\cdot)$ denotes the stop-gradient operator. The total loss $\mathcal{L}$ can be formulated as:
\begin{equation}
	\mathcal{L} = \alpha\mathcal{L}_{\mathrm{flow}} + \beta\mathcal{L}_{\mathrm{pre}} + \gamma\mathcal{L}_{\mathrm{mid}},
\end{equation}
where $\alpha$, $\beta$ and $\gamma$ are predefined hyperparameters used to balance the value of $\mathcal{L}$. The training process of our proposed CADFusion is presented in Alg.~\ref{alg}.

\section{Experiments}

\subsection{Experimental Setting}

\subsubsection{Degradation scenario Construction}


To cope with more challenging degradation scenarios, the simulation strategy by \cite{yi2024text} is conducted for artificially applying different degradation conditions to clean source images. Specifically, the degradation types include blur, haze, rain, noise, and stripe. Each source image is subject to no more than two types of degradation, since the presence of excessive degradations may cause substantial loss of the original information and violate realistic physical phenomena. 
Through varied combinations of degradation types, the constructed degraded dataset sufficiently promotes generalization during training, instead of converging to a particular degradation case. All samples from the $\text{M}^\text{3}$FD and MSRS dataset are processed in this way.

\subsubsection{Training Details}

In the teacher network, Qwen-Image-Edit \cite{wu2025qwen} employs a 27B-parameter model and the MM-DiT block comprises 60 ($N$) layers. The layer of the MM-DiT block in the student network is 8 ($n$). Qwen2.5-VL \cite{bai2025qwen2} uniformly adopts a 7B-parameter model. During the training phase, AdamW optimizer \cite{loshchilov2017decoupled} is used to update parameters of the student network, where the weight decay and learning rate are set to 1$e^{-2}$ and 1$e^{-4}$, respectively. 
We set the total number of steps to 100k. Clean and degraded source images from the $\text{M}^\text{3}$FD and MSRS datasets are utilized for training, which adopts a random pairing strategy for generalization. The hyperparameters $\alpha$, $\beta$ and $\gamma$ in the loss function are set to 0.8, 0.1 and 0.1, respectively. All experiments are performed on a PyTorch framework with 8 NVIDIA H20 Tensor Core GPUs and an Intel(R) Xeon(R) Platinum 8480+. Note that only a single GPU is required during the inference stage.

\subsubsection{Comparison Methods and Metrics}

For comparison, we introduce seven SOTA methods for degradation scenario modeling, $i.e.$, ControlFusion \cite{tang2025controlfusion}, TG-ECNet \cite{sun2025task}, OmniFuse \cite{zhang2025omnifuse}, URFusion \cite{xu2025urfusion}, SDSFusion \cite{chen2025sdsfusion}, Text-IF \cite{yi2024text} and DRMF \cite{tang2024drmf}. To ensure a more objective evaluation, entropy (EN), spatial frequency (SF), average gradient (AG) and standard deviation (SD) are employed for quantitative comparison. In down-stream tasks, we utilize YOLOv5 \cite{redmon2016you} and DeepLabV3+ \cite{chen2018encoder} to perform object detection and image segmentation, respectively. Moreover, Mean Average Precision (mAP@0.5) and Mean Intersection over Union (mIoU) are adopted as evaluation metrics for down-stream tasks.

\subsection{Comparative Results}

\subsubsection{Fusion Results Comparison}

\begin{figure*}[t]
	\centering
	\includegraphics[width=0.98\textwidth]{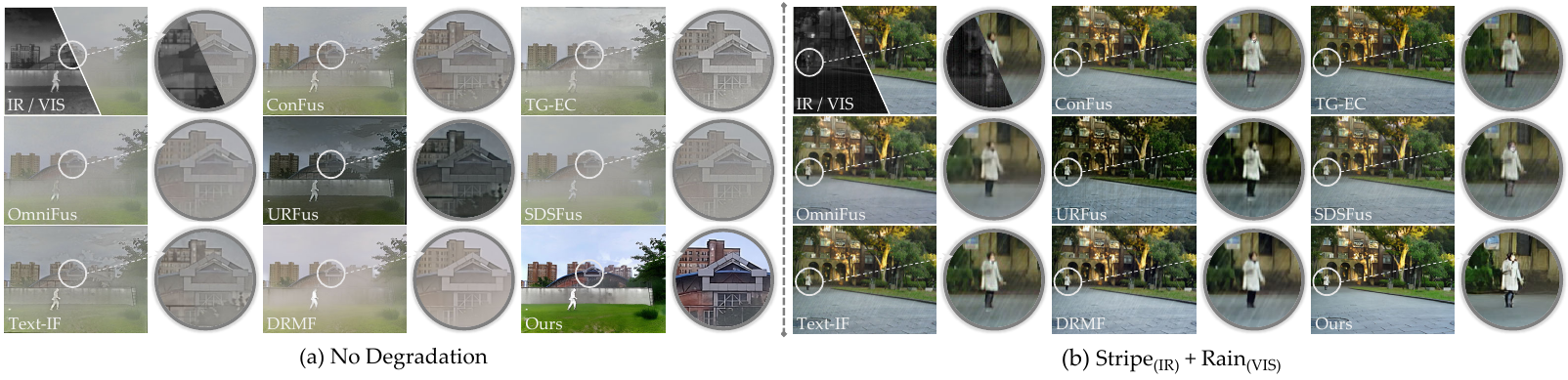}
	\caption{Fusion qualitative comparisons between SOTA methods and our CADFusion. (a) illustrates real-world smoke-degraded scenes from the $\text{M}^\text{3}$FD dataset, while (b) presents stripe (infrared images) with rain (visible images) degraded scenarios in the MSRS dataset. In all cases, CADFusion achieves high-quality results.}
	\label{fusion}	
\end{figure*}


\begin{figure*}[t]
	\centering
	\includegraphics[width=0.98\textwidth]{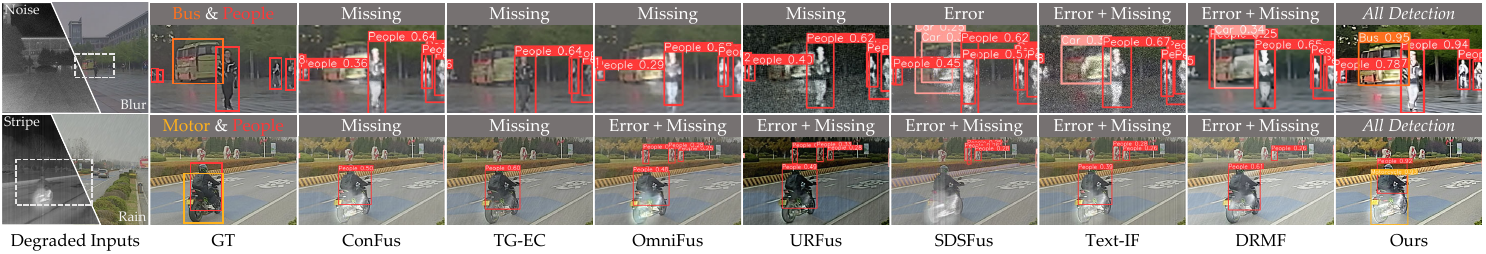}
	\caption{Detection qualitative comparisons between SOTA methods and our CADFusion. Under different degradation conditions, the proposed CADFusion effectively mitigates adverse artifacts, which can exhibit both high visual quality and reliable detection performance.}
	\label{detection}	
\end{figure*}

\begin{figure}[t]
	\centering
	\includegraphics[width=\linewidth]{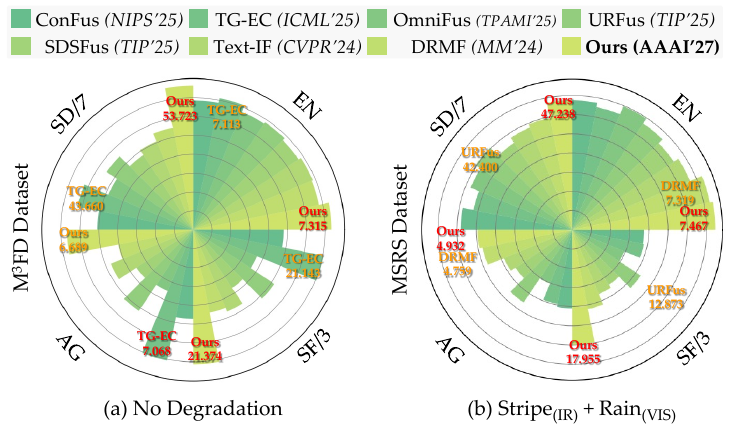}
	\caption{Fusion quantitative comparisons between SOTA methods and our CADFusion. For visualization under a common coordinate system, the value of SF and SD are normalized. The best and second-best results are highlighted in \textcolor{red}{red} and \textcolor{orange}{orange}, respectively.}
	\label{fusion quantitative}	
\end{figure}

Two sets of examples under different datasets and degradation conditions are presented in Fig.~\ref{fusion}. As shown in Fig.~\ref{fusion} (a), we conduct qualitative comparisons using real smoke-degraded samples from the $\text{M}^\text{3}$FD dataset. Specifically, TG-ECNet, OmniFuse and SDSFusion not only do not remove the smoke interference in the scene, but also fail to emphasize the person as a highlighted target. ControlFusion, Text-IF and DRMF are able to enhance the edge of person, but some detailed textures remain inadequately restored. The whole tone of URFusion is dark, which is less favorable for human visual perception. In contrast, our proposed CADFusion achieves detail-rich restoration, prominent target representation, and vibrant color rendering in real degraded scenes. Fig.~\ref{fusion} (b) shows a degradation scenario from the MSRS dataset, where infrared and visible images contain stripe and rain. URFusion seems to be ineffective in handling this degradation. Except for OmniFuse, other methods can suppress stripe artifacts, but remain insensitive to rain. Although OmniFuse performs well in mitigating degradations, it produces visually smooth outputs with low contrast. Benefiting from its strong degradation robustness, the proposed CADFusion preserves more fine-grained texture details. Fig.~\ref{fusion quantitative} reports quantitative fusion comparison results, where our method consistently ranks first or second across the metrics. It is clear that our CADFusion yields visually appealing fused images across different degradation conditions.

\subsubsection{Detection Results Comparison}

\looseness=-1 To further highlight the restoration capability of CADFusion, we display detection comparisons of different degradation in Fig.~\ref{detection}. The scene depicts five persons and a bus in the first example. ControlFusion, TG-ECNet, OmniFuse and URFusion exhibit missed detections of the bus. SDSFusion, Text-IF and DRMF tend to misclassify buses as cars, due to semantic confusion induced by degradation. These results sometimes exhibit overlapping bounding boxes on the same target. Patches of the second example illustrate a person riding a motorcycle. OmniFuse, URFusion, SDSFusion, Text-IF and DRMF incorrectly detect roadside signs as person. SDSFusion even fails to identify the presence of the main subject (person). In CADFusion, fusion results achieve both superior visual performance and accurate high-confidence detection of all targets. Table~\ref{down-stream quantitative} presents the quantitative metric $\mathrm{mAP@.5}$. Compared with other SOTA methods, our approach improves the average performance by 59.7\% under noise (IR) with blur (VIS), and by 23.3\% under stripe (IR) with rain (VIS). It can be concluded that CADFusion obtains friendly results on the detection task.

\subsubsection{Segmentation Results Comparison}

\begin{figure*}[t]
	\centering
	\includegraphics[width=0.98\textwidth]{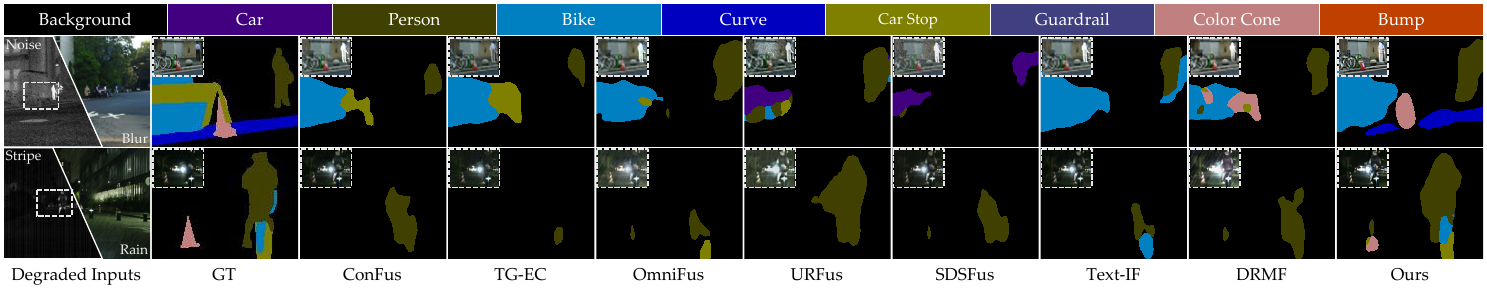}
	\caption{Segmentation qualitative comparisons between SOTA methods and our CADFusion. Notably, CADFusion remains robust to degradation and avoids generating ambiguous segmentation results.}
	\label{segmentation}	
\end{figure*}

\begin{table*}[t]
	\centering
	\setlength{\tabcolsep}{1.3pt}
	\begin{tabular}{cc|cccccccc}
		\toprule
		\multicolumn{2}{c|}{\multirow{2}{*}{\textbf{Metric}}}     & \multicolumn{8}{c}{\textbf{Method}}                                                                                    \\
		\multicolumn{2}{c|}{} & ConFus & TG-EC & OmniFus & URFus & SDSFus & Text-IF & DRMF & Ours           
		\\ 
		\midrule
		\multirow{2}{*}{$\text{Noise}_{\text{(IR)}}$ + $\text{Blur}_\text{(VIS)}$}  & $\mathrm{mAP@.5}$ & 0.550$_{\scriptscriptstyle \downarrow0.105}$ & \secondhl{\textbf{0.562}}$_{\scriptscriptstyle \downarrow0.107}$ & 0.542$_{\scriptscriptstyle \downarrow0.058}$ & 0.247$_{\scriptscriptstyle \downarrow0.399}$ & 0.245$_{\scriptscriptstyle \downarrow0.241}$ & 0.159$_{\scriptscriptstyle \downarrow0.500}$ & 0.421$_{\scriptscriptstyle \downarrow0.157}$ & \besthl{\textbf{0.622}}$_{\scriptscriptstyle \downarrow0.062}$ 
		\\
		& $\mathrm{mIoU}$ & \secondhl{\textbf{0.527}}$_{\scriptscriptstyle \downarrow0.039}$ & 0.508$_{\scriptscriptstyle \downarrow0.031}$ & 0.496$_{\scriptscriptstyle \downarrow0.029}$ & 0.275$_{\scriptscriptstyle \downarrow0.276}$ & 0.407$_{\scriptscriptstyle \downarrow0.153}$ & 0.513$_{\scriptscriptstyle \downarrow0.056}$ & 0.521$_{\scriptscriptstyle \downarrow0.027}$ & \besthl{\textbf{0.547}}$_{\scriptscriptstyle \downarrow0.041}$ 
		\\
		\midrule
		\multirow{2}{*}{$\text{Stripe}_{\text{(IR)}}$ + $\text{Rain}_{\text{(VIS)}}$} & $\mathrm{mAP@.5}$ & 0.628$_{\scriptscriptstyle \downarrow0.027}$ & 0.572$_{\scriptscriptstyle \downarrow0.097}$ & 0.546$_{\scriptscriptstyle \downarrow0.054}$ & \secondhl{\textbf{0.632}}$_{\scriptscriptstyle \downarrow0.014}$ & 0.359$_{\scriptscriptstyle \downarrow0.127}$ & 0.574$_{\scriptscriptstyle \downarrow0.085}$ & 0.494$_{\scriptscriptstyle \downarrow0.084}$ & \besthl{\textbf{0.671}}$_{\scriptscriptstyle \downarrow0.013}$ 
		\\
		& $\mathrm{mIoU}$ & 0.441$_{\scriptscriptstyle \downarrow0.125}$ & 0.352$_{\scriptscriptstyle \downarrow0.187}$ & \secondhl{\textbf{0.449}}$_{\scriptscriptstyle \downarrow0.076}$ & 0.401$_{\scriptscriptstyle \downarrow0.150}$ & 0.374$_{\scriptscriptstyle \downarrow0.185}$  & 0.390$_{\scriptscriptstyle \downarrow0.180}$   & 0.385$_{\scriptscriptstyle \downarrow0.164}$ & \besthl{\textbf{0.550}}$_{\scriptscriptstyle \downarrow0.038}$
		\\ 
		\bottomrule
	\end{tabular}
	\caption{Quantitative comparisons of down-stream tasks. The subscripts represent the performance drop compared with the corresponding clean results. The \besthl{\textbf{red}} and \secondhl{\textbf{blue}} colors denote the best and second-best results, respectively.}
	\label{down-stream quantitative}
\end{table*}

As depicted in Fig.~\ref{segmentation}, two sets of segmentation results on the MSRS dataset are shown. The patch in Example 1 includes several objects, $i.e.$, bike, car stop, color cone, curve and person. Owing to degradation disturbance, URFusion and SDSFusion segment bikes as a car. Other approaches exhibit limited sensitivity to the road curve as well. While our method does not successfully segment the region of car stop, it still delivers more accurate segmentation performance than compared methods. Example 2 is collected in a naturally dark nighttime environment, with different types of simulated degradation applied. TG-ECNet, OmniFuse and Text-IF are almost unable to segment the targets in this scene. URFusion merely provides a coarse outline of the person. Nevertheless, our CADFusion can reconstruct the scene of ``a person riding a bicycle on the road with a color cone nearby'' as faithful as possible. Table~\ref{down-stream quantitative} also reports the quantitative segmentation metric $\mathrm{mIoU}$ for each method. Overall, qualitative and quantitative results verify that our CADFusion yields highly accurate segmentation performance under degradation.

\subsection{Ablation Analysis}

\subsubsection{Analysis of Modules}

\begin{table}[t]
	\centering
	\small
	\setlength{\tabcolsep}{4pt}
	\begin{tabular}{cc|ccc|cccc}
		\toprule
		\multicolumn{2}{c|}{\multirow{2}{*}{\textbf{Model}}} & \multicolumn{3}{c|}{\textbf{Module}} & \multicolumn{4}{c}{\textbf{Metric}}                               \\
		\multicolumn{2}{c|}{} & $\mathcal{M}$ & $\mathcal{E}$ & $\mathcal{D}$ & EN & SF & AG & SD            
		\\ 
		\midrule
		\multirow{4}{*}{\rotatebox{90}{\textbf{$\text{M}^{\text{3}}$FD}}} & M1 & \ding{55} & \ding{55} & \ding{55} & 6.428 & 17.934 & 5.618 & 43.653 
		\\
		& M2 & \ding{51} & \ding{55} & \ding{55} & 6.927 & 17.636 & 5.867 & 45.778          
		\\
		& M3 & \ding{51} & \ding{51} & \ding{55} & 6.833 & 19.735 & 6.010 & 48.239          
		\\
		& Ours & \ding{51} & \ding{51} & \ding{51} & \besthl{\textbf{7.313}} & \besthl{\textbf{21.445}} & \besthl{\textbf{6.693}} & \besthl{\textbf{53.641}} 
		\\ 
		\midrule
		\multirow{4}{*}{\rotatebox{90}{\textbf{MSRS}}} & M1 & \ding{55} & \ding{55} & \ding{55} & 5.913 & 14.964 & 4.091 & 43.334          
		\\
		& M2 & \ding{51} & \ding{55} & \ding{55} & 6.146 & 15.125 & 4.226 & 45.692          
		\\
		& M3 & \ding{51} & \ding{51} & \ding{55} & 6.382 & 16.278 & 4.529 & 45.837          
		\\
		& Ours & \ding{51} & \ding{51} & \ding{51} & \besthl{\textbf{6.768}} & \besthl{\textbf{17.899}} & \besthl{\textbf{4.925}} & \besthl{\textbf{47.231}} 
		\\ 
		\bottomrule
	\end{tabular}
	\caption{Module ablation on the $\text{M}^\text{3}$FD and MSRS datasets.}
	\label{quantitative ablation module}
\end{table}

To demonstrate the effectiveness of each proposed module, Table~\ref{quantitative ablation module} presents an ablation study of modules on the $\text{M}^\text{3}$FD and MSRS datasets. $\mathcal{M}$, $\mathcal{E}$ and $\mathcal{D}$ denote Qwen2.5-VL, EAB and distillation process, respectively. M1 to M3 represent models that progressively incorporate $\mathcal{M}$, $\mathcal{E}$ and $\mathcal{D}$ in sequence. It is worth noting that these ablation studies are performed in the student network. In the first set, infrared and visible images are degraded by noise and haze. M2 reflects the capability of $\mathcal{M}$ to control the overall visual quality, whereas M3 emphasizes that $\mathcal{E}$ is able to refine fine-grained details in the scene. With the involvement of $\mathcal{D}$, CADFusion can distill rich target-specific representations from the teacher network, thereby injecting generative capacity of the teacher network into the student network. Fusion results of CADFusion remain robust with expected textures under degraded conditions. Similarly, the second group of examples further validates the role of each module. The qualitative results also suggest that the full model better retains the original scene content without obvious extraneous elements. Additional comparisons are provided in Fig.~\ref{module ablation} of the Appendix.

\subsubsection{Analysis of Generative Models}

\begin{table}[t]
	\centering
	\small
	\setlength{\tabcolsep}{1pt}
		\begin{tabular}{c|cccccc|c}
			\toprule
			\multirow{2}{*}{\textbf{Method}} & \multicolumn{6}{c|}{$\mathrm{AP@.5}$}                                                                           & \multirow{2}{*}{$\mathrm{mAP@.5}$} 
			\\
			& People & Car & Bus & Motor & Truck & Lamp &                        
			\\ 
			\midrule
			\textit{w/} T5 & 0.626 & 0.834 & 0.723 & 0.447 & 0.632 & 0.389 & 0.608                   
			\\
			Ours & \besthl{\textbf{0.640}} & \besthl{\textbf{0.851}} & \besthl{\textbf{0.743}} & \besthl{\textbf{0.503}} & \besthl{\textbf{0.700}} & \besthl{\textbf{0.475}} & \besthl{\textbf{0.652}}          
			\\ 
			\bottomrule
		\end{tabular}
	\caption{Generative-model ablation on the detection task.}
	\label{generative model ablation quantitative}
\end{table}

Qwen2.5-VL \cite{bai2025qwen2} is employed for feature extraction in the proposed CADFusion. This multimodal large language model incorporates visual information as part of conditions to improve contextual awareness and facilitate more controllable generation outputs. When Qwen2.5-VL is replaced with a single-modal model, such as T5 \cite{chung2024scaling}, the overall performance of fusion results may not be significantly affected; however, some details fail to be recovered well. Fig.~\ref{generative model ablation} in the Appendix shows that the T5-based model cannot fully reconstruct the vehicle under degradation, resulting in missed detections. By contrast, our CADFusion not only restores local details, but also preserves rich semantic features for facilitating down-stream tasks. Table~\ref{generative model ablation quantitative} reports the per-class $\mathrm{AP@0.5}$ and $\mathrm{mAP@0.5}$, which indicates that the proposed CADFusion achieves leading performance.

\subsubsection{Analysis of Loss  Function}

\begin{table}[t]
	\centering
	\small
	\setlength{\tabcolsep}{0.5pt}
	\begin{tabular}{c|ccc@{\hspace{4pt}}c|ccc}
		\toprule
		\textbf{Metric} & M4 & M5 & \textbf{Ours} & \textbf{Metric} & M4 & M5 & \textbf{Ours} \\
		\midrule
		Bac & 0.970 & 0.970 & \besthl{\textbf{0.972}} & C S & 0.453 & 0.428 & \besthl{\textbf{0.486}} \\
		Car & 0.790 & 0.794 & \besthl{\textbf{0.797}} & Gua & 0.433 & 0.371 & \besthl{\textbf{0.519}} \\
		Per & 0.540 & 0.540 & \besthl{\textbf{0.551}} & C C & 0.393 & 0.402 & \besthl{\textbf{0.437}} \\
		Bik & 0.555 & 0.532 & \besthl{\textbf{0.579}} & Bum & 0.251 & 0.329 & \besthl{\textbf{0.409}} \\
		Cur & 0.083 & 0.081 & \besthl{\textbf{0.173}} & mIoU & 0.496 & 0.494 & \besthl{\textbf{0.547}} \\
		\bottomrule
	\end{tabular}
	\caption{Loss-function ablation on the segmentation task.}
	\label{ablation loss quantitative}
\end{table}

Since loss functions play a crucial role in the distillation pipeline, we further conduct an ablation study on them. M4 denotes the model that only uses $\mathcal{L}_\mathrm{flow}$, while M5 represents the model without $\mathcal{L}_\mathrm{pre}$. Fig.~\ref{loss ablation} in the Appendix compares segmentation results under the noise-with-haze condition. Our results can accurately segment objects of different categories with high precision. When the employed loss function is incomplete, fusion results exhibit reduced sensitivity to local features in the scene. $\mathcal{L}_\mathrm{pre}$ helps distill the generative ability of the teacher network to the student network. The role of $\mathcal{L}_\mathrm{mid}$ is to correct distributions in the intermediate generation process. This flow-based form is not directly computed on source image features, which avoids the adverse effects caused by degradations. In addition, $\mathrm{IoU}$ for each class and $\mathrm{mIoU}$ are shown in Table~\ref{ablation loss quantitative}. With the full design of loss functions, our CADFusion can get an excellent score.

\section{Conclusion}

In this paper, a consistency-aware distillation network with generative models, called CADFusion, is proposed to realize the IVIF task under degraded scenes. We leverage generative capabilities to recover degradation disturbances for achieving robust fusion images. The image-conditioned generative targets and distillation losses provide supervision that helps reduce content drift in fused results. In addition, EAB in the student network highlights salient fusion tokens with lower computational overhead. Extensive experiments verify that our CADFusion achieves degradation-robust fusion results.

\section*{Acknowledgments}
This work was supported by the Fundamental Research Funds for the Central Universities (Grant number: FRF-TP-26-114) to Xiaowen Zhang.

\bibliography{CADFusion_AAAI2027}

@article{xu2025dream,
	title={Dream-IF: Dynamic Relative EnhAnceMent for Image Fusion},
	author={Xu, Xingxin and Cao, Bing and Li, Dongdong and Hu, Qinghua and Zhu, Pengfei},
	journal={arXiv preprint arXiv:2503.10109},
	year={2025}
}

@article{li2025a2rnet,
	title={A$^2$RNet: Adversarial Attack Resilient Network for Robust Infrared and Visible Image Fusion},
	author={Li, Jiawei and Yu, Hongwei and Chen, Jiansheng and Ding, Xinlong and Wang, Jinlong and Liu, Jinyuan and Zou, Bochao and Ma, Huimin},
	journal={Proceedings of the AAAI Conference on Artificial Intelligence},
	volume={39},
	number={5},
	pages={4770--4778},
	year={2025}
}

@inproceedings{ronneberger2015u,
	title={U-net: Convolutional networks for biomedical image segmentation},
	author={Ronneberger, Olaf and Fischer, Philipp and Brox, Thomas},
	booktitle={International Conference on Medical image computing and computer-assisted intervention},
	pages={234--241},
	year={2015},
	organization={Springer}
}

@inproceedings{liu2022target,
	title={Target-aware dual adversarial learning and a multi-scenario multi-modality benchmark to fuse infrared and visible for object detection},
	author={Liu, Jinyuan and Fan, Xin and Huang, Zhanbo and Wu, Guanyao and Liu, Risheng and Zhong, Wei and Luo, Zhongxuan},
	booktitle={Proceedings of the IEEE/CVF conference on computer vision and pattern recognition},
	pages={5802--5811},
	year={2022}
}

@article{tang2022image,
	title={Image fusion in the loop of high-level vision tasks: A semantic-aware real-time infrared and visible image fusion network},
	author={Tang, Linfeng and Yuan, Jiteng and Ma, Jiayi},
	journal={Information Fusion},
	volume={82},
	pages={28--42},
	year={2022},
	publisher={Elsevier}
}

@inproceedings{jia2021llvip,
	title={LLVIP: A visible-infrared paired dataset for low-light vision},
	author={Jia, Xinyu and Zhu, Chuang and Li, Minzhen and Tang, Wenqi and Zhou, Wenli},
	booktitle={Proceedings of the IEEE/CVF international conference on computer vision},
	pages={3496--3504},
	year={2021}
}

@inproceedings{sun2025task,
	title={Task-Gated Multi-Expert Collaboration Network for Degraded Multi-Modal Image Fusion},
	author={Sun, Yiming and Li, Xin and Zhu, Pengfei and Hu, Qinghua and Ren, Dongwei and Xu, Huiying and Zhu, Xinzhong},
	booktitle={International Conference on Machine Learning},
	pages={57571--57586},
	year={2025},
	organization={PMLR}
}

@inproceedings{Cao_2025_ICCV,
	author    = {Cao, Zihan and Zhong, Yu and Wang, Ziqi and Deng, Liang-Jian},
	title     = {MMAIF: Multi-task and Multi-degradation All-in-One for Image Fusion with Language Guidance},
	booktitle = {Proceedings of the IEEE/CVF International Conference on Computer Vision (ICCV)},
	month     = {October},
	year      = {2025},
	pages     = {11744-11754}
}

@inproceedings{tang2025controlfusion,
	title={ControlFusion: A Controllable Image Fusion Network with Language-Vision Degradation Prompts},
	author={Tang, Linfeng and Wang, Yeda and Cai, Zhanchuan and Jiang, Junjun and Ma, Jiayi},
	booktitle={The Thirty-ninth Annual Conference on Neural Information Processing Systems},
	year={2025}
}

@inproceedings{esser2024scaling,
	title={Scaling rectified flow transformers for high-resolution image synthesis},
	author={Esser, Patrick and Kulal, Sumith and Blattmann, Andreas and Entezari, Rahim and M{\"u}ller, Jonas and Saini, Harry and Levi, Yam and Lorenz, Dominik and Sauer, Axel and Boesel, Frederic and others},
	booktitle={Forty-first international conference on machine learning},
	year={2024}
}

@article{wu2025qwen,
	title={Qwen-image technical report},
	author={Wu, Chenfei and Li, Jiahao and Zhou, Jingren and Lin, Junyang and Gao, Kaiyuan and Yan, Kun and Yin, Sheng-ming and Bai, Shuai and Xu, Xiao and Chen, Yilei and others},
	journal={arXiv preprint arXiv:2508.02324},
	year={2025}
}

@misc{openai2025,
	title={Introducing 4o Image Generation},
	author={OpenAI},
	year={2025},
	url={https://openai.com/index/introducing-4o-image-generation/}
}

@misc{gemini2025,
	title={Gemini 2.5 Flash - Model Card},
	author={Google DeepMind},
	year= {2025},
	url={https://storage.googleapis.com/deepmind-media/Model-Cards/Gemini-2-5-Flash-Model-Card.pdf}
}

@misc{adobe2025,
	title={Firefly Image Model 4 Guide},
	author={Adobe},
	year={2025},
	url={https://www.adobe.com/cc-shared/assets/pdf/business/teams/sdk/firefly-image-model-4-guide-updated.pdf}
}

@article{li2023lrrnet,
	title={Lrrnet: A novel representation learning guided fusion network for infrared and visible images},
	author={Li, Hui and Xu, Tianyang and Wu, Xiao-Jun and Lu, Jiwen and Kittler, Josef},
	journal={IEEE transactions on pattern analysis and machine intelligence},
	volume={45},
	number={9},
	pages={11040--11052},
	year={2023},
	publisher={IEEE}
}

@article{bai2025qwen2,
	title={Qwen2. 5-vl technical report},
	author={Bai, Shuai and Chen, Keqin and Liu, Xuejing and Wang, Jialin and Ge, Wenbin and Song, Sibo and Dang, Kai and Wang, Peng and Wang, Shijie and Tang, Jun and others},
	journal={arXiv preprint arXiv:2502.13923},
	year={2025}
}

@article{su2024roformer,
	title={Roformer: Enhanced transformer with rotary position embedding},
	author={Su, Jianlin and Ahmed, Murtadha and Lu, Yu and Pan, Shengfeng and Bo, Wen and Liu, Yunfeng},
	journal={Neurocomputing},
	volume={568},
	pages={127063},
	year={2024},
	publisher={Elsevier}
}

@article{tong2023conditional,
	title={Conditional flow matching: Simulation-free dynamic optimal transport},
	author={Tong, Alexander and Malkin, Nikolay and Huguet, Guillaume and Zhang, Yanlei and Rector-Brooks, Jarrid and Fatras, Kilian and Wolf, Guy and Bengio, Yoshua},
	journal={arXiv preprint arXiv:2302.00482},
	volume={2},
	number={3},
	year={2023}
}

@inproceedings{yi2024text,
	title={Text-if: Leveraging semantic text guidance for degradation-aware and interactive image fusion},
	author={Yi, Xunpeng and Xu, Han and Zhang, Hao and Tang, Linfeng and Ma, Jiayi},
	booktitle={Proceedings of the IEEE/CVF Conference on Computer Vision and Pattern Recognition},
	pages={27026--27035},
	year={2024}
}

@article{loshchilov2017decoupled,
	title={Decoupled weight decay regularization},
	author={Loshchilov, Ilya and Hutter, Frank},
	journal={arXiv preprint arXiv:1711.05101},
	year={2017}
}

@article{zhang2025omnifuse,
	title={OmniFuse: Composite Degradation-Robust Image Fusion with Language-Driven Semantics},
	author={Zhang, Hao and Cao, Lei and Zuo, Xuhui and Shao, Zhenfeng and Ma, Jiayi},
	journal={IEEE Transactions on Pattern Analysis and Machine Intelligence},
	year={2025},
	publisher={IEEE}
}

@article{xu2025urfusion,
	title={Urfusion: Unsupervised unified degradation-robust image fusion network},
	author={Xu, Han and Yi, Xunpeng and Lu, Chen and Liu, Guangcan and Ma, Jiayi},
	journal={IEEE Transactions on Image Processing},
	year={2025},
	publisher={IEEE}
}

@article{chen2025sdsfusion,
	title={SDSFusion: A Semantic-Aware Infrared and Visible Image Fusion Network for Degraded Scenes},
	author={Chen, Jun and Yang, Liling and Yu, Wei and Gong, Wenping and Cai, Zhanchuan and Ma, Jiayi},
	journal={IEEE Transactions on Image Processing},
	year={2025},
	publisher={IEEE}
}

@inproceedings{tang2024drmf,
	title={DRMF: Degradation-robust multi-modal image fusion via composable diffusion prior},
	author={Tang, Linfeng and Deng, Yuxin and Yi, Xunpeng and Yan, Qinglong and Yuan, Yixuan and Ma, Jiayi},
	booktitle={Proceedings of the 32nd ACM International Conference on Multimedia},
	pages={8546--8555},
	year={2024}
}

@inproceedings{redmon2016you,
	title={You only look once: Unified, real-time object detection},
	author={Redmon, Joseph and Divvala, Santosh and Girshick, Ross and Farhadi, Ali},
	booktitle={Proceedings of the IEEE conference on computer vision and pattern recognition},
	pages={779--788},
	year={2016}
}

@inproceedings{chen2018encoder,
	title={Encoder-decoder with atrous separable convolution for semantic image segmentation},
	author={Chen, Liang-Chieh and Zhu, Yukun and Papandreou, George and Schroff, Florian and Adam, Hartwig},
	booktitle={Proceedings of the European conference on computer vision (ECCV)},
	pages={801--818},
	year={2018}
}

@article{chung2024scaling,
	title={Scaling instruction-finetuned language models},
	author={Chung, Hyung Won and Hou, Le and Longpre, Shayne and Zoph, Barret and Tay, Yi and Fedus, William and Li, Yunxuan and Wang, Xuezhi and Dehghani, Mostafa and Brahma, Siddhartha and others},
	journal={Journal of Machine Learning Research},
	volume={25},
	number={70},
	pages={1--53},
	year={2024}
}

@article{li2026multi,
	title={Multi-Scale Spatial Channel Joint Representation for General Multi-Modality Image Fusion With Self-Supervision},
	author={Li, Jiawei and Chen, Jiansheng and Liu, Jinyuan and Yu, Hongwei and Ding, Xinlong and Ma, Huimin},
	journal={IEEE Transactions on Multimedia},
	year={2026},
	publisher={IEEE}
}

@article{liu2024infrared,
	title={Infrared and visible image fusion: From data compatibility to task adaption},
	author={Liu, Jinyuan and Wu, Guanyao and Liu, Zhu and Wang, Di and Jiang, Zhiying and Ma, Long and Zhong, Wei and Fan, Xin and Liu, Risheng},
	journal={IEEE Transactions on Pattern Analysis and Machine Intelligence},
	volume={47},
	number={4},
	pages={2349--2369},
	year={2024},
	publisher={IEEE}
}

@inproceedings{li2023learning,
	title={Learning a graph neural network with cross modality interaction for image fusion},
	author={Li, Jiawei and Chen, Jiansheng and Liu, Jinyuan and Ma, Huimin},
	booktitle={Proceedings of the 31st ACM international conference on multimedia},
	pages={4471--4479},
	year={2023}
}

@article{liu2024promptfusion,
	title={PromptFusion: Harmonized semantic prompt learning for infrared and visible image fusion},
	author={Liu, Jinyuan and Li, Xingyuan and Wang, Zirui and Jiang, Zhiying and Zhong, Wei and Fan, Wei and Xu, Bin},
	journal={IEEE/CAA Journal of Automatica Sinica},
	year={2024},
	publisher={IEEE}
}

@article{li2023rgb,
	title={A RGB-thermal image segmentation method based on parameter sharing and attention fusion for safe autonomous driving},
	author={Li, Guofa and Lin, Yongjie and Ouyang, Delin and Li, Shen and Luo, Xiao and Qu, Xingda and Pi, Dawei and Li, Shengbo Eben},
	journal={IEEE Transactions on Intelligent Transportation Systems},
	volume={25},
	number={6},
	pages={5122--5137},
	year={2023},
	publisher={IEEE}
}

@article{ma2025bilevel,
	title={Bilevel fast scene adaptation for low-light image enhancement},
	author={Ma, Long and Jin, Dian and An, Nan and Liu, Jinyuan and Fan, Xin and Luo, Zhongxuan and Liu, Risheng},
	journal={International Journal of Computer Vision},
	volume={133},
	number={11},
	pages={8234--8252},
	year={2025},
	publisher={Springer}
}

@inproceedings{li2025difiisr,
	title={Difiisr: A diffusion model with gradient guidance for infrared image super-resolution},
	author={Li, Xingyuan and Wang, Zirui and Zou, Yang and Chen, Zhixin and Ma, Jun and Jiang, Zhiying and Ma, Long and Liu, Jinyuan},
	booktitle={Proceedings of the Computer Vision and Pattern Recognition Conference},
	pages={7534--7544},
	year={2025}
}

@article{li2023gesenet,
	title={Gesenet: A general semantic-guided network with couple mask ensemble for medical image fusion},
	author={Li, Jiawei and Liu, Jinyuan and Zhou, Shihua and Zhang, Qiang and Kasabov, Nikola K},
	journal={IEEE Transactions on Neural Networks and Learning Systems},
	year={2023},
	publisher={IEEE}
}

@article{jiang2024multispectral,
	title={Multispectral image stitching via global-aware quadrature pyramid regression},
	author={Jiang, Zhiying and Zhang, Zengxi and Liu, Jinyuan and Fan, Xin and Liu, Risheng},
	journal={IEEE Transactions on Image Processing},
	year={2024},
	publisher={IEEE}
}

@article{jiang2025harmonized,
	title={Harmonized domain enabled alternate search for infrared and visible image alignment},
	author={Jiang, Zhiying and Zhang, Zengxi and Liu, Jinyuan},
	journal={IEEE Transactions on Image Processing},
	year={2025},
	publisher={IEEE}
}

@inproceedings{zhao2024image,
	title={Image Fusion via Vision-Language Model},
	author={Zhao, Zixiang and Deng, Lilun and Bai, Haowen and Cui, Yukun and Zhang, Zhipeng and Zhang, Yulun and Qin, Haotong and Chen, Dongdong and Zhang, Jiangshe and Wang, Peng and others},
	booktitle={International Conference on Machine Learning},
	pages={60749--60765},
	year={2024},
	organization={PMLR}
}

@article{bai2025refusion,
	title={Refusion: Learning image fusion from reconstruction with learnable loss via meta-learning},
	author={Bai, Haowen and Zhao, Zixiang and Zhang, Jiangshe and Wu, Yichen and Deng, Lilun and Cui, Yukun and Jiang, Baisong and Xu, Shuang},
	journal={International Journal of Computer Vision},
	volume={133},
	number={5},
	pages={2547--2567},
	year={2025},
	publisher={Springer}
}

@inproceedings{rombach2022high,
	title={High-resolution image synthesis with latent diffusion models},
	author={Rombach, Robin and Blattmann, Andreas and Lorenz, Dominik and Esser, Patrick and Ommer, Bj{\"o}rn},
	booktitle={Proceedings of the IEEE/CVF conference on computer vision and pattern recognition},
	pages={10684--10695},
	year={2022}
}

@article{liang2025fusioninv,
	title={FusionINV: A Diffusion-Based Approach for Multimodal Image Fusion},
	author={Liang, Pengwei and Jiang, Junjun and Ma, Qing and Wang, Chenyang and Liu, Xianming and Ma, Jiayi},
	journal={IEEE Transactions on Image Processing},
	year={2025},
	publisher={IEEE}
}

@inproceedings{bai2025task,
	title={Task-driven Image Fusion with Learnable Fusion Loss},
	author={Bai, Haowen and Zhang, Jiangshe and Zhao, Zixiang and Wu, Yichen and Deng, Lilun and Cui, Yukun and Feng, Tao and Xu, Shuang},
	booktitle={Proceedings of the Computer Vision and Pattern Recognition Conference},
	pages={7457--7468},
	year={2025}
}

@article{liu2024coconet,
	title={Coconet: Coupled contrastive learning network with multi-level feature ensemble for multi-modality image fusion},
	author={Liu, Jinyuan and Lin, Runjia and Wu, Guanyao and Liu, Risheng and Luo, Zhongxuan and Fan, Xin},
	journal={International Journal of Computer Vision},
	volume={132},
	number={5},
	pages={1748--1775},
	year={2024},
	publisher={Springer}
}

@inproceedings{xu2025scalar,
	title={{SCALAR}: Scale-wise Controllable Visual Autoregressive Learning},
	author={Xu, Ryan and Jin, Dongyang and Bai, Yancheng and Lan, Rui and Duan, Xu and Sun, Lei and Chu, Xiangxiang},
	booktitle={Proceedings of the AAAI Conference on Artificial Intelligence},
	volume={40},
	pages={11379--11387},
	year={2026}
}

@inproceedings{jin2025scar,
	title={Semantic Context Matters: Improving Conditioning for Autoregressive Models},
	author={Jin, Dongyang and Xu, Ryan and Zeng, Jianhao and Lan, Rui and Bai, Yancheng and Sun, Lei and Chu, Xiangxiang},
	booktitle={Proceedings of the IEEE/CVF Conference on Computer Vision and Pattern Recognition},
	year={2026}
}

@inproceedings{yu2026medusa,
	title={{MEDUSA}: Motion Elimination in Diffusion Using Spectral Attack},
	author={Yu, Hongwei and Zha, Daoqing and Ding, Xinlong and Li, Jiawei and Zhuo, Junbao and Liu, Qiankun and Ma, Huimin and Chen, Jiansheng},
	booktitle={International Conference on Machine Learning},
	year={2026}
}

@inproceedings{yu2026hybrid,
	title={Hybrid Reinforcement Learning for One-step Degraded Infrared and Visible Image Fusion},
	author={Yu, Hongwei and Zha, Daoqing and Li, Jiawei and Bai, Yancheng and Sun, Lei and Chu, Xiangxiang},
	booktitle={Advances in Neural Information Processing Systems},
	year={2026}
}

@article{li2026focusing,
	title={Focusing on Object Relations in Scenes: A Multi-collaborative Graph-structured Framework for Infrared and Visible Image Fusion},
	author={Li, Jiawei and Yu, Hongwei and Ding, Xinlong and Wang, E. and Liu, Qiankun and Liu, Jinyuan and Ma, Huimin and Chen, Jiansheng},
	journal={Information Fusion},
	year={2026}
}

@inproceedings{yu2025dadet,
	title={{DADet}: Safeguarding Image Conditional Diffusion Models against Adversarial and Backdoor Attacks via Diffusion Anomaly Detection},
	author={Yu, Hongwei and Ding, Xinlong and Li, Jiawei and Wang, Jinlong and Zhang, Yudong and Wang, R. and Ma, Huimin and Chen, Jiansheng},
	booktitle={Proceedings of the IEEE/CVF International Conference on Computer Vision},
	pages={17411--17421},
	year={2025}
}

@inproceedings{hua2026decoupling,
	title={Decoupling Cross-Modality Manifold Discrepancy: Leveraging Visible Diffusion Priors for Infrared Super-Resolution},
	author={Hua, Y. and Yu, Hongwei and Li, Jiawei and Liu, Qiankun and Ma, Huimin and Chen, Jiansheng},
	booktitle={Proceedings of the ACM International Conference on Multimedia},
	year={2026}
}

@article{yu2024step,
	title={Step Vulnerability Guided Mean Fluctuation Adversarial Attack against Conditional Diffusion Models},
	author={Yu, Hongwei and Chen, Jiansheng and Ding, Xinlong and Zhang, Yudong and Tang, Ting and Ma, Huimin},
	journal={Proceedings of the AAAI Conference on Artificial Intelligence},
	volume={38},
	number={7},
	pages={6791--6799},
	year={2024}
}

@inproceedings{li2025ldrps,
	title={{LD-RPS}: Zero-Shot Unified Image Restoration via Latent Diffusion Recurrent Posterior Sampling},
	author={Li, Huaqiu and Wang, Yong and Huang, Tongwen and Huang, Hailang and Wang, Haoqian and Chu, Xiangxiang},
	booktitle={Proceedings of the IEEE/CVF International Conference on Computer Vision},
	pages={13684--13694},
	year={2025}
}

@inproceedings{wang2026fe2e,
	title={From Editor to Dense Geometry Estimator},
	author={Wang, JiYuan and Lin, Chunyu and Sun, Lei and Liu, Rongying and Nie, Lang and Li, Mingxing and Liao, Kang and Chu, Xiangxiang and Zhao, Yao},
	booktitle={Proceedings of the IEEE/CVF Conference on Computer Vision and Pattern Recognition},
	year={2026}
}

@article{he2025ragsr,
	title={{RAGSR}: Regional Attention Guided Diffusion for Image Super-Resolution},
	author={He, Haodong and Bai, Yancheng and Lan, Rui and Duan, Xu and Sun, Lei and Chu, Xiangxiang and Xia, Gui-Song},
	journal={arXiv preprint arXiv:2508.16158},
	year={2025}
}

\appendix
\twocolumn[{%
	\centering
	{\Large\bfseries Appendix\par}
	\vspace{6pt}
	\includegraphics[width=0.75\textwidth]{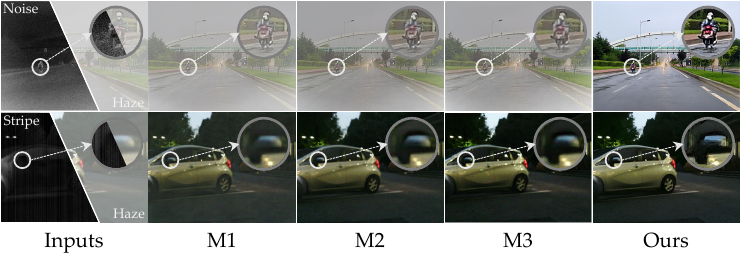}
	\captionof{figure}{Ablation qualitative analysis of modules. Two scenes $i.e.$, noise with haze and stripe with haze are selected in the $\text{M}^\text{3}$FD and MSRS dataset.}\label{module ablation}
	\vspace{10pt}
	\includegraphics[width=0.75\textwidth]{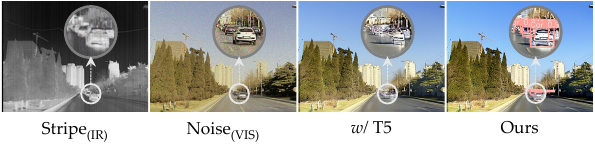}
	\captionof{figure}{Ablation qualitative analysis of generative models. We show their performance in the detection task.}\label{generative model ablation}
	\vspace{14pt}
}]
\renewcommand{\dbltopfraction}{0.95}
\renewcommand{\dblfloatpagefraction}{0.8}
\renewcommand{\textfraction}{0.05}
\setcounter{dbltopnumber}{3}

In \textbf{Appendix}, we provide more detailed network specifications, experimental settings and comparative results for demonstrating the proposed CADFusion more clearly.

\section{Additional Ablation Results}

\begin{figure*}[t]
	\centering
	\includegraphics[width=0.98\textwidth]{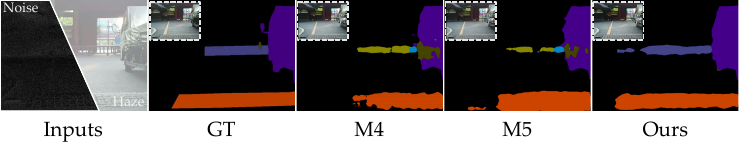}
	\caption{Ablation qualitative analysis of loss function. We show their performance in the segmentation task.}
	\label{loss ablation}
\end{figure*}

\section{System Prompt}

We introduce Qwen-Image-Edit and Qwen2.5-VL into the distillation pipeline to provide image-conditioned guidance that helps reduce content drift. The system prompt is kept the same as in the original settings, as detailed below:\\
\texttt{<|im\_start|>system}\\
{\small\texttt{Describe the key features of the input image (color, shape, size, texture, objects, background), then explain how the user's text instruction should alter or modify the image. Generate a new image that meets the user's requirements while maintaining consistency with the original input where appropriate.}}\\
\texttt{<|im\_end|>}

\section{Dataset Selection}

In the proposed CADFusion, we select the $\text{M}^\text{3}$FD and MSRS datasets for experimental validation. The $\text{M}^\text{3}$FD dataset contains several real-world degraded scenarios, including smoke and low-light conditions. Furthermore, it also comprises 4200 image pairs annotated with detection labels. The MSRS dataset includes overexposed and nighttime scenes and consists of 1444 image pairs with segmentation annotations. These annotations cover most common object categories, $e.g.$, person, car and bus.

\section{Analysis of Consistency}

\begin{figure*}[t]
	\centering
	\includegraphics[width=0.98\textwidth]{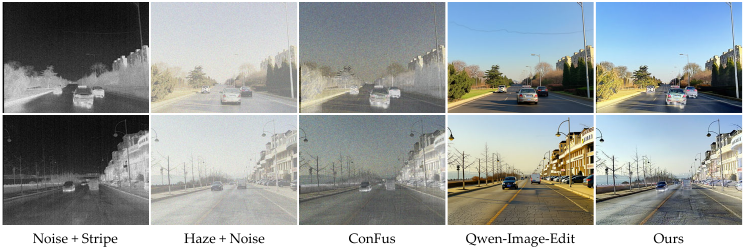}
	\caption{Qualitative comparison of scene content preservation under degradation.}
	\label{Consistency}
\end{figure*}

Within image generation pipelines, researchers typically produce synthesized outputs by supplying a reference image to the generative model. However, the generated content may deviate from the reference because of the flexibility of learned priors. Such content drift conflicts with the IVIF objective of providing a faithful and clearer representation of objects within a scene.

The proposed CADFusion exploits generative models to perform robust IVIF in degraded scenarios. We seek to preserve global scene content while restoring fine details and textures disrupted by degradation. The qualitative comparison in Fig.~\ref{Consistency} suggests that our method reduces visible content drift compared with existing approaches and restoration based solely on generative models.

\section{Comparative Results in Various Degradations}

Due to space limitations in the main text, we present further qualitative and quantitative results for additional degradation scenarios here. When the source images suffer from severe degradation, other SOTA methods exhibit a pronounced decline in downstream performance, whereas our method is able to maintain satisfactory quality.

\begin{figure*}[tp]
\centering
\begin{minipage}[t]{0.48\textwidth}
	\centering
	\includegraphics[width=\linewidth]{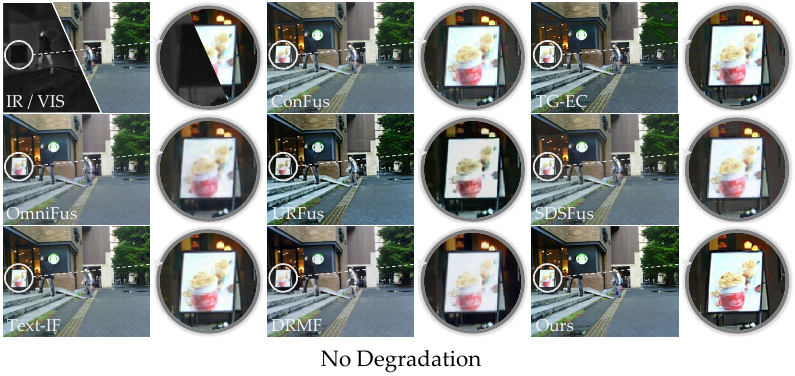}
	\caption{Fusion qualitative comparisons under no degradation scenario of the MSRS dataset.}
\end{minipage}\hfill
\begin{minipage}[t]{0.48\textwidth}
	\centering
	\includegraphics[width=\linewidth]{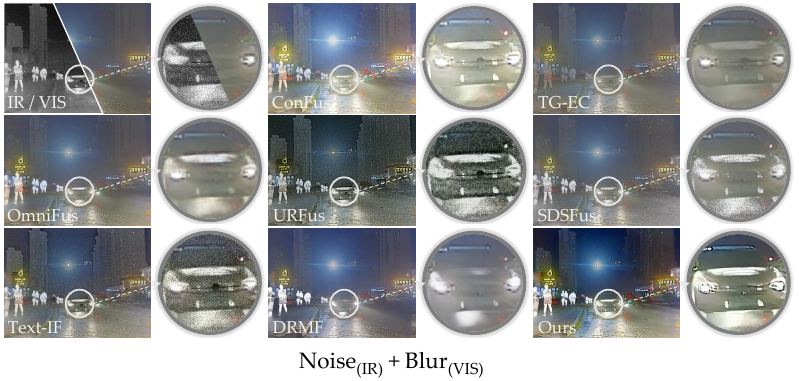}
	\caption{Fusion qualitative comparisons under Noise(IR)-Blur(VIS) scenario of the $\text{M}^\text{3}$FD dataset.}
\end{minipage}

\vspace{8pt}
\begin{minipage}[t]{0.48\textwidth}
	\centering
	\includegraphics[width=\linewidth]{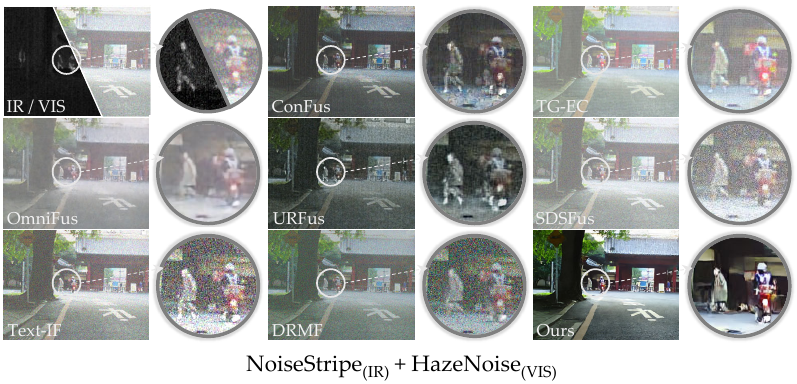}
	\caption{Fusion qualitative comparisons under NoiseStripe(IR)-HazeNoise(VIS) scenario of the MSRS dataset.}
\end{minipage}\hfill
\begin{minipage}[t]{0.48\textwidth}
	\centering
	\includegraphics[width=\linewidth]{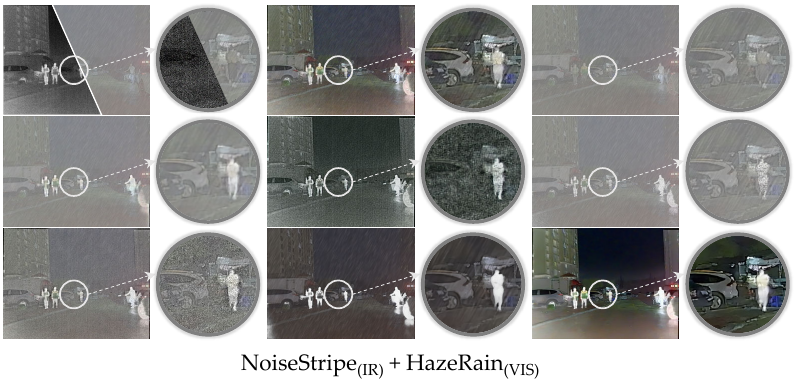}
	\caption{Fusion qualitative comparisons under NoiseStripe(IR)-HazeRain(VIS) scenario of the $\text{M}^\text{3}$FD dataset.}
\end{minipage}
\end{figure*}

\begin{table*}[tp]
{
	\centering
	\begin{tabular}{c|cccc|cccc}
		\toprule
		\multirow{2}{*}{\textbf{Method}}
		& \multicolumn{4}{c|}{\textbf{$\text{M}^\text{3}$FD}}
		& \multicolumn{4}{c}{\textbf{MSRS}}
		\\
		& EN & SF & AG & SD
		& EN & SF & AG & SD
		\\
		\midrule
		ConFus & 6.730 & 20.561 & 8.012 & 30.340
		& 5.979 & 10.677 & 3.995 & 23.668
		\\
		TG-EC  & 6.137 & 12.323 & 4.268 & 18.459
		& 5.903 & 11.322 & 3.683 & 19.008
		\\
		OmniFus & 5.512 & 5.042 & 1.783 & 13.596
		& 5.488 & 4.713 & 1.587 & 17.306
		\\
		URFus  & 6.821 & 18.442 & 8.224 & 31.727
		& 6.392 & 13.452 & 5.933 & 25.957
		\\
		SDSFus & 6.420 & 27.768 & 9.422 & 21.947
		& 6.549 & 28.408 & 9.243 & 25.163
		\\
		Text-IF & \secondhl{\textbf{7.053}} & \besthl{\textbf{41.892}} & \secondhl{\textbf{14.458}} & \secondhl{\textbf{35.534}}
		& \secondhl{\textbf{6.971}} & 28.111 & \secondhl{\textbf{13.155}} & \secondhl{\textbf{34.045}}
		\\
		DRMF   & 6.742 & 25.711 & 8.962 & 29.983
		& 6.784 & \secondhl{\textbf{34.264}} & 11.282 & 29.085
		\\
		Ours   & \besthl{\textbf{7.304}} & \secondhl{\textbf{30.930}} & \besthl{\textbf{16.489}} & \besthl{\textbf{53.476}}
		& \besthl{\textbf{7.070}} & \besthl{\textbf{38.012}} & \besthl{\textbf{14.955}} & \besthl{\textbf{46.636}}
		\\
		\bottomrule
	\end{tabular}
	\caption{Quantitative comparison of fusion under NoiseStripe(IR)-HazeNoise(VIS) scenario.}
}
	\vspace{8pt}
{
	\centering
	\begin{tabular}{c|cccc|cccc}
		\toprule
		\multirow{2}{*}{\textbf{Method}}
		& \multicolumn{4}{c|}{\textbf{$\text{M}^\text{3}$FD}}
		& \multicolumn{4}{c}{\textbf{MSRS}}
		\\
		& EN & SF & AG & SD
		& EN & SF & AG & SD
		\\
		\midrule
		ConFus & 6.697 & 11.629 & 4.253 & 31.411 & \secondhl{\textbf{6.593}} & 10.496 & 3.711 & \secondhl{\textbf{37.900}}
		\\
		TG-EC  & 5.715 & 7.484 & 2.792 & 15.041 & 5.761 & 7.098 & 2.567 & 18.404
		\\
		OmniFus & 5.566 & 4.606 & 1.759 & 15.468 & 5.604 & 4.152 & 1.509 & 18.523
		\\
		URFus  & 6.992 & 21.350 & 9.517 & \secondhl{\textbf{35.978}} & 6.390 & \secondhl{\textbf{14.680}} & \secondhl{\textbf{4.433}} & 26.314
		\\
		SDSFus & 5.797 & 8.770 & 3.209 & 16.639 & 5.743 & 6.101 & 2.392 & 19.854
		\\
		Text-IF & \secondhl{\textbf{7.010}} & \secondhl{\textbf{35.725}} & \secondhl{\textbf{14.559}} & 32.747 & 6.305 & 10.030 & 3.678 & 29.045
		\\
		DRMF   & 6.464 & 8.964 & 2.994 & 30.103 & 6.354 & 8.127 & 2.748 & 33.814
		\\
		Ours   & \besthl{\textbf{7.312}} & \besthl{\textbf{38.346}} & \besthl{\textbf{16.630}} & \besthl{\textbf{53.626}} & \besthl{\textbf{6.776}} & \besthl{\textbf{17.950}} & \besthl{\textbf{4.935}} & \besthl{\textbf{47.142}}
		\\
		\bottomrule
	\end{tabular}
	\caption{Quantitative comparison of fusion under NoiseStripe(IR)-HazeRain(VIS) scenario.}
}\end{table*}

\begin{table}[tp]
{
	\centering\small\setlength{\tabcolsep}{2.5pt}
	\begin{tabular}{c|cccccc|c}
		\toprule
		&\multicolumn{6}{c|}{$\mathrm{AP@.5}$} &
		\\
		\multirow{-2}{*}{\textbf{Method}} & People & Car & Bus & Motor & Truck & Lamp &
		\multirow{-2}{*}{$\mathrm{mAP@.5}$}
		\\
		\midrule
		ConFus & 0.655 & \secondhl{\textbf{0.866}} & 0.733 & 0.449 & 0.692 & \secondhl{\textbf{0.533}} & 0.655
		\\
		TG-EC & 0.614 & 0.856 & \secondhl{\textbf{0.796}} & 0.507 & \secondhl{\textbf{0.715}} & 0.526 & \secondhl{\textbf{0.669}}
		\\
		OmniFus & 0.616 & 0.843 & 0.690 & 0.265 & 0.679 & 0.506 & 0.600
		\\
		URFus & 0.610 & 0.850 & 0.779 & 0.426 & 0.702 & 0.513 & 0.646
		\\
		SDSFus & 0.612 & 0.769 & 0.505 & 0.289 & 0.449 & 0.288 & 0.486
		\\
		Text-IF & \secondhl{\textbf{0.658}} & 0.858 & 0.751 & 0.468 & 0.701 & 0.522 & 0.659
		\\
		DRMF & 0.590 & 0.831 & 0.683 & 0.342 & 0.563 & 0.458 & 0.578
		\\
		Ours & \besthl{\textbf{0.670}} & \besthl{\textbf{0.868}} & \besthl{\textbf{0.797}} & \secondhl{\textbf{0.503}} & \besthl{\textbf{0.719}} & \besthl{\textbf{0.549}} & \besthl{\textbf{0.684}}
		\\
		\bottomrule
	\end{tabular}
	\caption{Quantitative comparison of detection under no degradation scenario.}
}
	\vspace{8pt}
{
	\centering\small\setlength{\tabcolsep}{2.5pt}
	\begin{tabular}{c|cccccc|c}
		\toprule
		&\multicolumn{6}{c|}{$\mathrm{AP@.5}$} &
		\\
		\multirow{-2}{*}{\textbf{Method}} & People & Car & Bus & Motor & Truck & Lamp &
		\multirow{-2}{*}{$\mathrm{mAP@.5}$}
		\\
		\midrule
		ConFus & \secondhl{\textbf{0.621}} & 0.782 & 0.680 & 0.310 & 0.548 & 0.356 & 0.550
		\\
		TG-EC & 0.532 & 0.773 & \secondhl{\textbf{0.724}} & \secondhl{\textbf{0.380}} & 0.551 & \secondhl{\textbf{0.412}} & \secondhl{\textbf{0.562}}
		\\
		OmniFus & 0.600 & \secondhl{\textbf{0.814}} & 0.627 & 0.226 & \secondhl{\textbf{0.589}} & 0.398 & 0.542
		\\
		URFus & 0.501 & 0.467 & 0.275 & 0.045 & 0.097 & 0.094 & 0.247
		\\
		SDSFus & 0.457 & 0.549 & 0.103 & 0.065 & 0.132 & 0.162 & 0.245
		\\
		Text-IF & 0.440 & 0.406 & 0.053 & 0.002 & 0.011 & 0.039 & 0.159
		\\
		DRMF & 0.514 & 0.716 & 0.486 & 0.269 & 0.326 & 0.213 & 0.421
		\\
		Ours & \besthl{\textbf{0.632}} & \besthl{\textbf{0.823}} & \besthl{\textbf{0.744}} & \besthl{\textbf{0.439}} & \besthl{\textbf{0.651}} & \besthl{\textbf{0.445}} & \besthl{\textbf{0.622}}
		\\
		\bottomrule
	\end{tabular}
	\caption{Quantitative comparison of detection under Noise(IR)-Blur(VIS) scenario.}
}
	\vspace{8pt}
{
	\centering\small\setlength{\tabcolsep}{2.5pt}
	\begin{tabular}{c|cccccc|c}
		\toprule
		&\multicolumn{6}{c|}{$\mathrm{AP@.5}$} &
		\\
		\multirow{-2}{*}{\textbf{Method}} & People & Car & Bus & Motor & Truck & Lamp &
		\multirow{-2}{*}{$\mathrm{mAP@.5}$}
		\\
		\midrule
		ConFus & \secondhl{\textbf{0.653}} & \secondhl{\textbf{0.851}} & 0.717 & \secondhl{\textbf{0.414}} & 0.635 & 0.495 & 0.628
		\\
		TG-EC & 0.563 & 0.801 & 0.660 & 0.353 & 0.575 & 0.483 & 0.572
		\\
		OmniFus & 0.598 & 0.811 & 0.629 & 0.238 & 0.593 & 0.406 & 0.546
		\\
		URFus & 0.609 & 0.791 & \secondhl{\textbf{0.747}} & 0.391 & \secondhl{\textbf{0.676}} & \besthl{\textbf{0.580}} & \secondhl{\textbf{0.632}}
		\\
		SDSFus & 0.605 & 0.682 & 0.261 & 0.138 & 0.251 & 0.215 & 0.359
		\\
		Text-IF & \besthl{\textbf{0.653}} & 0.796 & 0.641 & 0.296 & 0.593 & 0.463 & 0.574
		\\
		DRMF & 0.582 & 0.786 & 0.436 & 0.264 & 0.506 & 0.393 & 0.494
		\\
		Ours & 0.648 & \secondhl{\textbf{0.847}} & \besthl{\textbf{0.777}} & \besthl{\textbf{0.489}} & \besthl{\textbf{0.727}} & \secondhl{\textbf{0.537}} & \besthl{\textbf{0.671}}
		\\
		\bottomrule
	\end{tabular}
	\caption{Quantitative comparison of detection under Stripe(IR)-Rain(VIS) scenario.}
}\end{table}

\begin{table}[tp]
{
	\centering\small\setlength{\tabcolsep}{2.5pt}
	\begin{tabular}{c|cccccc|c}
		\toprule
		&\multicolumn{6}{c|}{$\mathrm{AP@.5}$} &
		\\
		\multirow{-2}{*}{\textbf{Method}} & People & Car & Bus & Motor & Truck & Lamp &
		\multirow{-2}{*}{$\mathrm{mAP@.5}$}
		\\
		\midrule
		ConFus & \secondhl{\textbf{0.522}} & \secondhl{\textbf{0.475}} & 0.094 & 0.010 & 0.041 & 0.030 & \secondhl{\textbf{0.196}}
		\\
		TG-EC & 0.316 & 0.397 & 0.053 & / & 0.023 & 0.012 & 0.134
		\\
		OmniFus & 0.350 & 0.467 & 0.022 & 0.011 & \secondhl{\textbf{0.069}} & 0.041 & 0.160
		\\
		URFus & 0.477 & 0.447 & 0.048 & / & 0.036 & 0.022 & 0.172
		\\
		SDSFus & 0.249 & 0.230 & / & / & 0.011 & / & 0.081
		\\
		Text-IF & 0.365 & 0.411 & 0.091 & / & 0.016 & \secondhl{\textbf{0.054}} & 0.156
		\\
		DRMF & 0.431 & 0.400 & \secondhl{\textbf{0.101}} & \secondhl{\textbf{0.026}} & 0.034 & / & 0.165
		\\
		Ours & \besthl{\textbf{0.623}} & \besthl{\textbf{0.810}} & \besthl{\textbf{0.740}} & \besthl{\textbf{0.383}} & \besthl{\textbf{0.631}} & \besthl{\textbf{0.340}} & \besthl{\textbf{0.588}}
		\\
		\bottomrule
	\end{tabular}
	\caption{Quantitative comparison of detection under NoiseStripe(IR)-HazeNoise(VIS) scenario.}
}
	\vspace{8pt}
{
	\centering\small\setlength{\tabcolsep}{2.5pt}
	\begin{tabular}{c|cccccc|c}
		\toprule
		&\multicolumn{6}{c|}{$\mathrm{AP@.5}$} &
		\\
		\multirow{-2}{*}{\textbf{Method}} & People & Car & Bus & Motor & Truck & Lamp &
		\multirow{-2}{*}{$\mathrm{mAP@.5}$}
		\\
		\midrule
		ConFus & \secondhl{\textbf{0.621}} & \secondhl{\textbf{0.762}} & \secondhl{\textbf{0.535}} & \secondhl{\textbf{0.222}} & 0.305 & \secondhl{\textbf{0.299}} & \secondhl{\textbf{0.457}}
		\\
		TG-EC & 0.202 & 0.580 & 0.219 & 0.041 & 0.194 & 0.150 & 0.231
		\\
		OmniFus & 0.393 & 0.582 & 0.238 & 0.026 & 0.167 & 0.089 & 0.249
		\\
		URFus & 0.469 & 0.400 & 0.024 & / & 0.005 & 0.019 & 0.153
		\\
		SDSFus & 0.283 & 0.552 & 0.038 & 0.008 & 0.065 & 0.101 & 0.175
		\\
		Text-IF & 0.444 & 0.621 & 0.251 & 0.096 & 0.142 & 0.158 & 0.285
		\\
		DRMF & 0.535 & 0.667 & 0.330 & 0.170 & \secondhl{\textbf{0.333}} & 0.166 & 0.367
		\\
		Ours & \besthl{\textbf{0.655}} & \besthl{\textbf{0.857}} & \besthl{\textbf{0.776}} & \besthl{\textbf{0.445}} & \besthl{\textbf{0.712}} & \besthl{\textbf{0.511}} & \besthl{\textbf{0.660}}
		\\
		\bottomrule
	\end{tabular}
	\caption{Quantitative comparison of detection under NoiseStripe(IR)-HazeRain(VIS) scenario.}
}\end{table}

\begin{table*}[p]
{
	\centering
	\setlength{\tabcolsep}{6pt}
	\begin{tabular}{c|ccccccccc|c}
		\toprule
		&\multicolumn{9}{c|}{$\mathrm{IoU}$} &
		\\
		\multirow{-2}{*}{\textbf{Method}} & BG & Car & Person & Bike & Curve & C S & GR & C C & Bump &
		\multirow{-2}{*}{$\mathrm{mIoU}$}
		\\
		\midrule
		ConFus & \besthl{\textbf{0.973}} & 0.827 & \besthl{\textbf{0.604}} & 0.616 & \besthl{\textbf{0.224}} & 0.477 & 0.571 & 0.327 & \secondhl{\textbf{0.481}} & 0.567
		\\
		TG-EC & 0.971 & 0.793 & \secondhl{\textbf{0.594}} & 0.590 & 0.098 & 0.493 & 0.553 & 0.358 & 0.404 & 0.539
		\\
		OmniFus & 0.970 & 0.803 & 0.521 & 0.556 & 0.121 & 0.483 & 0.495 & 0.416 & 0.365 & 0.526
		\\
		URFus & 0.971 & 0.813 & 0.579 & 0.597 & 0.163 & 0.510 & 0.543 & 0.358 & 0.430 & 0.552
		\\
		SDSFus & 0.972 & 0.813 & 0.584 & 0.582 & 0.161 & 0.531 & 0.587 & 0.371 & 0.433 & 0.560
		\\
		Text-IF & \secondhl{\textbf{0.973}} & \besthl{\textbf{0.828}} & 0.587 & \besthl{\textbf{0.625}} & 0.127 & \secondhl{\textbf{0.535}} & 0.607 & \secondhl{\textbf{0.426}} & 0.425 & \secondhl{\textbf{0.570}}
		\\
		DRMF & 0.970 & 0.795 & 0.564 & 0.601 & 0.133 & 0.489 & \secondhl{\textbf{0.638}} & 0.424 & 0.324 & 0.549
		\\
		Ours & 0.972 & \secondhl{\textbf{0.827}} & 0.593 & \secondhl{\textbf{0.623}} & \secondhl{\textbf{0.176}} & \besthl{\textbf{0.540}} & \besthl{\textbf{0.629}} & \besthl{\textbf{0.440}} & \besthl{\textbf{0.490}} & \besthl{\textbf{0.588}}
		\\
		\bottomrule
	\end{tabular}
	\caption{Quantitative comparison of segmentation under no degradation scenario.}
}
	\vspace{8pt}
{
	\centering
	\setlength{\tabcolsep}{6pt}
	\begin{tabular}{c|ccccccccc|c}
		\toprule
		&\multicolumn{9}{c|}{$\mathrm{IoU}$} &
		\\
		\multirow{-2}{*}{\textbf{Method}} & BG & Car & Person & Bike & Curve & C S & GR & C C & Bump &
		\multirow{-2}{*}{$\mathrm{mIoU}$}
		\\
		\midrule
		ConFus & \secondhl{\textbf{0.970}} & \besthl{\textbf{0.797}} & \besthl{\textbf{0.556}} & \secondhl{\textbf{0.542}} & 0.173 & 0.478 & 0.449 & 0.335 & \secondhl{\textbf{0.444}} & \secondhl{\textbf{0.527}}
		\\
		TG-EC & 0.968 & 0.778 & 0.486 & 0.522 & 0.105 & 0.444 & \secondhl{\textbf{0.541}} & 0.328 & 0.403 & 0.508
		\\
		OmniFus & 0.967 & 0.757 & 0.484 & 0.499 & 0.142 & 0.443 & 0.348 & \secondhl{\textbf{0.382}} & 0.441 & 0.496
		\\
		URFus & 0.950 & 0.504 & 0.315 & 0.251 & 0.047 & 0.194 & 0.005 & 0.165 & 0.001 & 0.275
		\\
		SDSFus & 0.959 & 0.659 & 0.315 & 0.279 & 0.008 & 0.305 & 0.423 & 0.234 & 0.402 & 0.407
		\\
		Text-IF & 0.968 & 0.775 & 0.541 & 0.505 & 0.140 & 0.461 & 0.497 & 0.323 & 0.412 & 0.513
		\\
		DRMF & 0.968 & 0.771 & 0.533 & 0.532 & \secondhl{\textbf{0.186}} & \secondhl{\textbf{0.482}} & 0.511 & 0.374 & 0.332 & 0.521
		\\
		Ours & \besthl{\textbf{0.970}} & \secondhl{\textbf{0.787}} & \secondhl{\textbf{0.544}} & \besthl{\textbf{0.546}} & \besthl{\textbf{0.173}} & \besthl{\textbf{0.492}} & \besthl{\textbf{0.523}} & \besthl{\textbf{0.438}} & \besthl{\textbf{0.453}} & \besthl{\textbf{0.547}}
		\\
		\bottomrule
	\end{tabular}
	\caption{Quantitative comparison of segmentation under Noise(IR)-Blur(VIS) scenario.}
}
	\vspace{8pt}
{
	\centering
	\setlength{\tabcolsep}{6pt}
	\begin{tabular}{c|ccccccccc|c}
		\toprule
		&\multicolumn{9}{c|}{$\mathrm{IoU}$} &
		\\
		\multirow{-2}{*}{\textbf{Method}} & BG & Car & Person & Bike & Curve & C S & GR & C C & Bump &
		\multirow{-2}{*}{$\mathrm{mIoU}$}
		\\
		\midrule
		ConFus & \secondhl{\textbf{0.965}} & 0.711 & \secondhl{\textbf{0.545}} & \secondhl{\textbf{0.563}} & 0.001 & \secondhl{\textbf{0.392}} & 0.306 & 0.326 & 0.143 & 0.441
		\\
		TG-EC & 0.956 & 0.596 & 0.361 & 0.439 & 0.001 & 0.208 & 0.243 & 0.220 & 0.139 & 0.352
		\\
		OmniFus & 0.965 & \secondhl{\textbf{0.756}} & 0.466 & 0.489 & \secondhl{\textbf{0.007}} & 0.317 & \secondhl{\textbf{0.326}} & \secondhl{\textbf{0.357}} & \secondhl{\textbf{0.289}} & \secondhl{\textbf{0.449}}
		\\
		URFus & 0.962 & 0.685 & 0.513 & 0.498 & 0.003 & 0.303 & 0.297 & 0.173 & 0.142 & 0.401
		\\
		SDSFus & 0.958 & 0.585 & 0.460 & 0.460 & 0.001 & 0.289 & 0.236 & 0.249 & 0.115 & 0.374
		\\
		Text-IF & 0.961 & 0.661 & 0.511 & 0.484 & 0.001 & 0.230 & 0.283 & 0.264 & 0.106 & 0.390
		\\
		DRMF & 0.961 & 0.681 & 0.490 & 0.425 & 0.003 & 0.230 & 0.264 & 0.290 & 0.008 & 0.385
		\\
		Ours & \besthl{\textbf{0.972}} & \besthl{\textbf{0.798}} & \besthl{\textbf{0.551}} & \besthl{\textbf{0.579}} & \besthl{\textbf{0.180}} & \besthl{\textbf{0.491}} & \besthl{\textbf{0.537}} & \besthl{\textbf{0.438}} & \besthl{\textbf{0.401}} & \besthl{\textbf{0.550}}
		\\
		\bottomrule
	\end{tabular}
	\caption{Quantitative comparison of segmentation under Stripe(IR)-Rain(VIS) scenario.}
}\end{table*}

\begin{table*}[p]
{
	\centering
	\setlength{\tabcolsep}{6pt}
	\begin{tabular}{c|ccccccccc|c}
		\toprule
		&\multicolumn{9}{c|}{$\mathrm{IoU}$} &
		\\
		\multirow{-2}{*}{\textbf{Method}} & BG & Car & Person & Bike & Curve & C S & GR & C C & Bump &
		\multirow{-2}{*}{$\mathrm{mIoU}$}
		\\
		\midrule
		ConFus & 0.942 & 0.363 & 0.216 & \secondhl{\textbf{0.279}} & 0.001 & 0.005 & / & 0.004 & / & 0.213
		\\
		TG-EC & 0.944 & 0.417 & 0.232 & 0.171 & / & 0.007 & \secondhl{\textbf{0.001}} & 0.008 & 0.007 & 0.223
		\\
		OmniFus & \secondhl{\textbf{0.945}} & \secondhl{\textbf{0.440}} & 0.272 & 0.185 & / & \secondhl{\textbf{0.008}} & / & \secondhl{\textbf{0.109}} & \secondhl{\textbf{0.008}} & \secondhl{\textbf{0.236}}
		\\
		URFus & 0.933 & 0.159 & 0.185 & 0.212 & 0.001 & \secondhl{\textbf{0.001}} & / & / & / & 0.169
		\\
		SDSFus & 0.927 & 0.007 & / & 0.006 & / & / & / & / & / & 0.119
		\\
		Text-IF & 0.928 & 0.006 & 0.003 & 0.007 & / & / & / & / & / & 0.123
		\\
		DRMF & 0.931 & 0.007 & \secondhl{\textbf{0.347}} & 0.007 & / & / & / & / & / & 0.159
		\\
		Ours & \besthl{\textbf{0.967}} & \besthl{\textbf{0.760}} & \besthl{\textbf{0.521}} & \besthl{\textbf{0.507}} & \besthl{\textbf{0.137}} & \besthl{\textbf{0.400}} & \besthl{\textbf{0.445}} & \besthl{\textbf{0.352}} & \besthl{\textbf{0.009}} & \besthl{\textbf{0.463}}
		\\
		\bottomrule
	\end{tabular}
	\caption{Quantitative comparison of segmentation under NoiseStripe(IR)-HazeNoise(VIS) scenario.}
}
	\vspace{8pt}
{
	\centering
	\setlength{\tabcolsep}{6pt}
	\begin{tabular}{c|ccccccccc|c}
		\toprule
		&\multicolumn{9}{c|}{$\mathrm{IoU}$} &
		\\
		\multirow{-2}{*}{\textbf{Method}} & BG & Car & Person & Bike & Curve & C S & GR & C C & Bump &
		\multirow{-2}{*}{$\mathrm{mIoU}$}
		\\
		\midrule
		ConFus & \secondhl{\textbf{0.964}} & \secondhl{\textbf{0.696}} & \secondhl{\textbf{0.488}} & \secondhl{\textbf{0.542}} & \secondhl{\textbf{0.001}} & \secondhl{\textbf{0.319}} & 0.008 & \secondhl{\textbf{0.287}} & \secondhl{\textbf{0.182}} & \secondhl{\textbf{0.397}}
		\\
		TG-EC & 0.940 & 0.311 & 0.413 & 0.243 & / & 0.005 & 0.001 & 0.008 & / & 0.199
		\\
		OmniFus & 0.949 & 0.509 & 0.274 & 0.247 & / & 0.134 & \secondhl{\textbf{0.135}} & 0.008 & 0.105 & 0.271
		\\
		URFus & 0.933 & 0.134 & 0.212 & 0.240 & / & 0.004 & / & / & / & 0.174
		\\
		SDSFus & 0.938 & 0.280 & 0.129 & 0.219 & / & 0.005 & 0.003 & 0.007 & / & 0.193
		\\
		Text-IF & 0.945 & 0.387 & 0.262 & 0.283 & / & 0.006 & 0.002 & 0.106 & 0.003 & 0.233
		\\
		DRMF & 0.954 & 0.557 & 0.438 & 0.337 & / & 0.110 & 0.108 & 0.174 & 0.004 & 0.304
		\\
		Ours & \besthl{\textbf{0.970}} & \besthl{\textbf{0.782}} & \besthl{\textbf{0.551}} & \besthl{\textbf{0.552}} & \besthl{\textbf{0.162}} & \besthl{\textbf{0.479}} & \besthl{\textbf{0.516}} & \besthl{\textbf{0.421}} & \besthl{\textbf{0.335}} & \besthl{\textbf{0.530}}
		\\
		\bottomrule
	\end{tabular}
	\caption{Quantitative comparison of segmentation under NoiseStripe(IR)-HazeRain(VIS) scenario.}
}\end{table*}

\end{document}